%% file: main.tex
\documentclass{article}
\usepackage{alus_preprint,times}

\ifdefined\XeTeXversion
  \usepackage{fontspec}
\fi

\usepackage{amsmath}
\usepackage{amssymb}
\usepackage{bm}
\usepackage{graphicx,float}
\usepackage{booktabs,array}
\usepackage{xcolor,colortbl}
\definecolor{alusblue}{gray}{0.935}
\definecolor{alusgray}{RGB}{243,243,243}
\definecolor{alusgreen}{RGB}{0,125,65}
\usepackage[hidelinks]{hyperref}
\usepackage{url}

\DeclareUrlCommand\pth{\urlstyle{tt}}

\newcommand{\fitwidth}[1]{%
  #1}

\newcommand{\sd}[1]{\,\ensuremath{{}_{\pm #1}}}

\title{\raggedright Supervision Mechanisms in Implicit\\\mbox{Chain-of-Thought}: Targets, Allocation, and Space}

\input{authors.tex}

\begin{document}

\maketitle

\begin{abstract}
We study supervision mechanisms in implicit chain-of-thought models along three dimensions: the quantities to align (Targets), the updates to supervise directly (Allocation), and the dimension and directions of the alignment space (Space). Mathematical analysis reveals how different supervision targets organize reasoning errors: local update targets constrain discrepancies in individual state changes, whereas cumulative update targets aggregate these discrepancies across steps. Controlled comparisons in a shared three-update student show that, with local update targets, extending direct supervision to intermediate updates in the answer subspace further improves reasoning accuracy. The choice of supervision space also matters: with all valid local updates supervised, the answer subspace outperforms full-space alignment and rank-matched random subspaces, highlighting the role of direction selection beyond dimensionality reduction. Based on these findings, we introduce Answer-guided Local Update Supervision (ALUS), which aligns teacher and student changes between consecutive hidden states at every valid update. Alignment uses a fixed subspace derived from output-weight rows for training-answer tokens and adds no inference-time modules. ALUS reaches $41.17\pm0.20\%$ on GPT-2/GSM8K, 8.31 percentage points above no alignment and 4.88 above the strongest adapted baseline within the shared student. Experiments with Pythia-1B and nonnumeric ProsQA provide further evidence for the effectiveness of ALUS.
\end{abstract}

\section{Introduction}
Explicit chain-of-thought (CoT) enables language models to work through a problem by generating intermediate reasoning text before an answer \citep{wei2022cot}. Expressing this computation as natural-language tokens increases generation length and inference cost. Implicit CoT reduces reliance on intermediate text by internalizing reasoning in hidden states through distillation or continuous hidden-state feedback \citep{deng2023implicit,hao2024coconut}. This shift changes the supervision problem: explicit rationales provide token-level prediction targets, but there is no directly observed label for what each reasoning state should represent. The training problem is therefore to use explicit reasoning traces to supervise these hidden states effectively.

Existing methods obtain supervision from teacher representations, including pre-answer hidden states, compressed key--value caches, and low-rank trajectory statistics \citep{shen2025codi,kuzina2025kava,solgi2026lori}, or connect hidden states to textual reasoning through step reconstruction and span alignment \citep{wei2026simcot,chu2026spot}.

Recent work has begun to explain how supervision affects learning in latent reasoning. \citet{chen2026effectivesupervision} relate supervision design to the reasoning information recoverable from hidden states. In looped language models, \citet{sharma2026dense} identify a complementary issue: normalized readouts can hide hidden-state scale changes from the immediate prediction loss, even with supervision at every loop.

Even for a fixed teacher trajectory, how to supervise the student remains an open question. Suppose the errors in the first two student updates cancel. After the second step, the cumulative change matches the teacher's, yet each update still differs from its teacher counterpart. Should we constrain the state the student reaches, the cumulative change from its initial state, or the local change at each step? At which steps and along which directions in hidden space should we impose these constraints?

We study three supervision choices: \textbf{Targets} defines the quantities matched between teacher and student, \textbf{Allocation} determines which updates receive direct supervision, and \textbf{Space} specifies the dimension and directions of the supervision space. We combine mathematical analysis with empirical comparisons in a shared recurrent student, keeping student computation fixed. Our contributions are:
\begin{enumerate}
\setlength{\itemsep}{2pt}
\setlength{\parskip}{0pt}
\item \textbf{Analysis of supervision mechanisms.} We analyze how Targets, Allocation, and Space shape supervision in implicit chain-of-thought models. When all valid updates are supervised in the same space, local and cumulative updates have identical conditions for exact matching. Yet they aggregate errors across steps differently and yield different reasoning accuracies in controlled comparisons. Directly supervising intermediate updates in the answer subspace improves accuracy. Comparisons between subspaces of equal rank further show that the choice of directions matters.
\item \textbf{ALUS training method.} Building on our analysis of these three dimensions, we introduce Answer-guided Local Update Supervision (ALUS). ALUS aligns the teacher's and student's changes between consecutive hidden states in an answer subspace constructed from output weights for the training answer vocabulary. It applies direct supervision at every valid update. Projection acts only in the alignment loss, adding no inference-time modules.
\item \textbf{Empirical evaluation across reasoning settings.} ALUS reaches $41.17\pm0.20\%$ on GPT-2/GSM8K, 4.88 percentage points above the strongest adapted baseline within the shared student. Pythia-1B/GSM8K extends the comparisons of all three supervision choices to a second backbone, while GPT-2/ProsQA supports the effectiveness of ALUS on a nonnumeric reasoning task.
\end{enumerate}

\section{Related Work}
\textbf{Internalizing textual reasoning.} Explicit reasoning traces can guide the transition to implicit computation during training. Early work transfers textual CoT into an implicit student through knowledge distillation \citep{deng2023implicit}; stepwise internalization instead progressively removes reasoning tokens during fine-tuning \citep{deng2024explicitcotimplicitcot}. Coconut replaces explicit reasoning steps with continuous hidden-state feedback over a training curriculum \citep{hao2024coconut}. RiM similarly uses reasoning-step prediction to train fixed memory blocks before shifting to iterative answer refinement \citep{aichberger2026rim}. These curricula use textual supervision to establish internal computation before reducing dependence on intermediate text.

\textbf{Distilling teacher representations.} A key choice in representation distillation is how to summarize a longer teacher trace for the student. CODI aligns states immediately before answer generation \citep{shen2025codi}, whereas CCoT predicts selected intermediate hidden states \citep{cheng2024compressedchainthoughtefficient} and KaVa distills compressed key--value caches \citep{kuzina2025kava}. LoRi transfers aggregate trajectory structure by matching first- and second-order statistics in teacher-derived low-rank subspaces, together with an answer-boundary anchor \citep{solgi2026lori}. Related feature-distillation work also considers which representation directions to retain: Flex-KD selects teacher coordinates by output sensitivity to accommodate a narrower student \citep{saadi2025flexkd}. ALUS aligns individual teacher--student updates in a fixed answer subspace while retaining the student's full hidden dimension.

\textbf{Textual and semantic supervision.} Latent states can also be supervised through the reasoning content they express. SIM-CoT reconstructs the text associated with each latent step using an auxiliary decoder \citep{wei2026simcot}, while LOTUS supervises latent positions with reasoning-token prediction through the language model's output head \citep{fan2026lotus}. Semantic matching provides a related alternative to text generation: SemCoT compares implicit and textual reasoning through a contrastively trained sentence encoder \citep{he2025semcot}, and SPOT aligns pause states with teacher spans after mapping both to probability-weighted token embeddings through frozen vocabulary parameters \citep{chu2026spot}. ALUS also uses output weights to guide supervision, constructing a fixed linear subspace from training-answer tokens in which to match state updates.

\textbf{Understanding supervision mechanisms.} \citet{chen2026effectivesupervision} compare matching latent states to mean reasoning-step embeddings with reconstructing the steps as text. Their space axis separates geometric from generative supervision; our Space axis selects the dimension and directions of the matching subspace. They also study progressive rationale-suffix prediction and use a shared reconstruction probe on frozen states to relate recoverable reasoning information to performance. In looped language models, \citet{sharma2026dense} show how normalized readouts can leave hidden-state scale invisible to the immediate prediction loss despite supervision at every loop. Building on these studies, we ask how direct alignment turns information from a teacher's reasoning trajectory into learning signals for the student. In a fixed subspace, the full sequence of local updates determines the sequence of cumulative updates and vice versa. This lets us study how error aggregation affects learning while holding the information in the teacher trajectory fixed. We also hold student computation fixed to test the effect of directly supervising intermediate updates and match subspace rank to isolate the role of direction selection.

\section{Study Design: Targets, Allocation, and Space}
\label{sec:method}
\begin{figure}[!htbp]
\centering
\includegraphics[width=\linewidth]{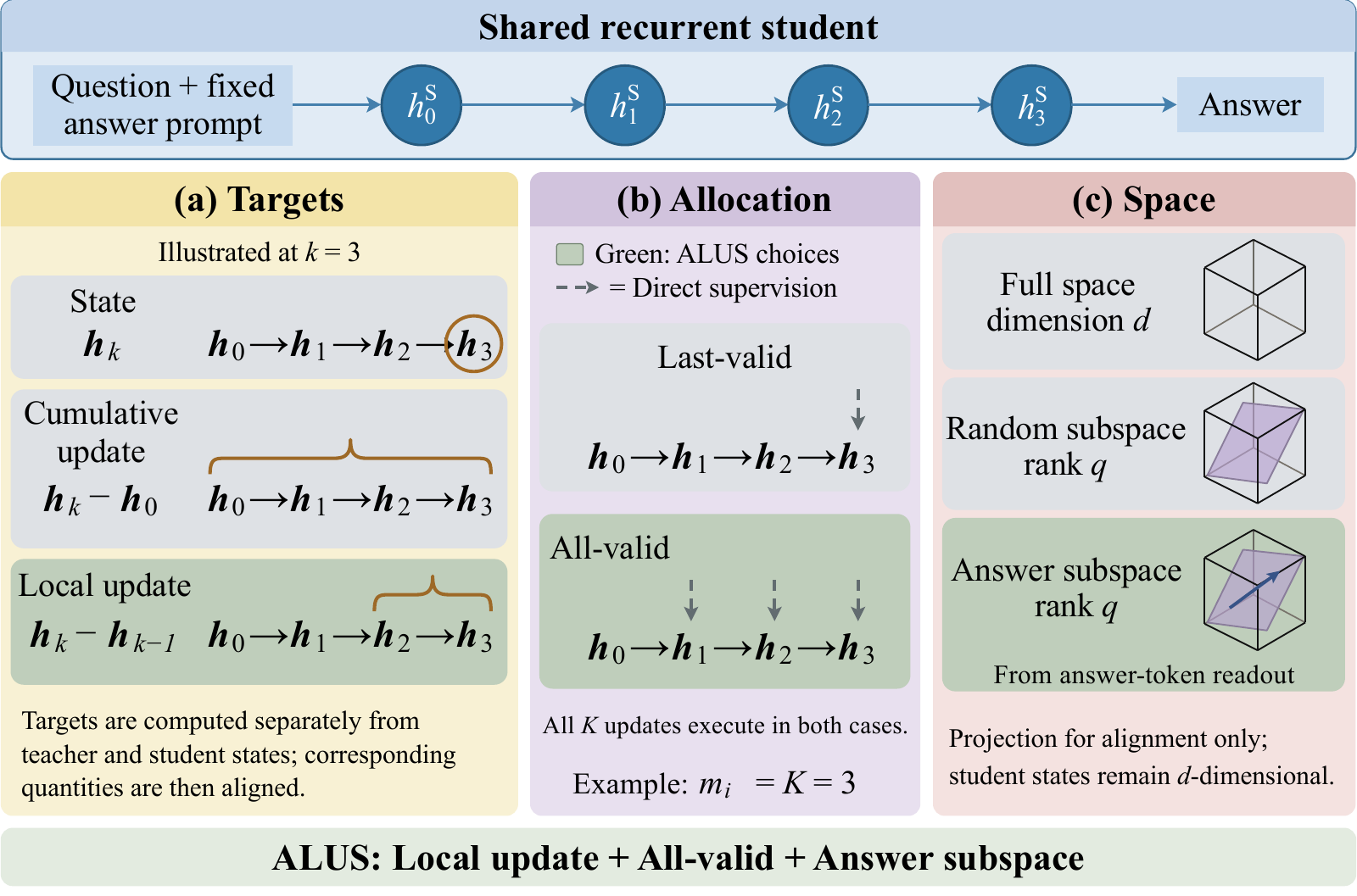}
\caption{\textbf{Supervision choices under a shared recurrent student.} Targets selects state, cumulative-update, or local-update quantities; Allocation selects all valid updates or only the last valid update for direct supervision; Space selects the dimension and directions used for alignment. ALUS combines local-update targets, all-valid supervision, and the answer subspace. All configurations in a comparison execute the same $K$ student updates and retain recurrent backpropagation. Projection acts only in the alignment loss; student states retain their full dimension.}
\label{fig:supervision-design}
\end{figure}

Our comparisons use a shared recurrent student and vary its teacher--student alignment objective. A frozen teacher provides states from explicit reasoning text, while the student advances through continuous hidden-state feedback. All implicit students in the main comparisons share two training objectives: answer prediction after recurrence and reference-text prediction in a separate teacher-forced branch of the same student. We vary the alignment term along Targets, Allocation, and Space while keeping student computation fixed (Figure~\ref{fig:supervision-design}). Section~\ref{sec:alus-instance} combines these choices in ALUS and gives the complete training objective.

\textbf{Teacher states.} Each example contains a question $x$, an answer $y$, and a rationale $r$. A CoT-SFT teacher with the student's backbone is frozen during student training. We partition a retained rationale prefix into at most $K$ nonempty spans ($K=3$ throughout our controlled comparisons), giving $0\leq m_i\leq K$ valid spans for example $i$. At layer $\ell$, $h^T_{0,\ell}$ is the question-prefix state and $h^T_{k,\ell}$ is the final-token state of span $k$, including preceding context. Appendix~\ref{app:text-prefix} specifies prefix construction and segmentation.

\textbf{Student states.} The student reads a prefix $\bar x$ containing the question and a fixed answer prompt, performs $K$ continuous updates, and then generates the answer. Let $h^S_{k,\ell}$ be its final-position state at layer $\ell$ after update $k$, $L$ the final layer, $E_\theta$ the embedding map, and $H_{\theta,\ell}$ the layer output. Then
\begin{equation}\label{eq:student-recurrence}
\begin{aligned}
h^S_{0,\ell}&=H_{\theta,\ell}(E_\theta(\bar x))_{\mathrm{last}},\\
e_k&=h^S_{k-1,L},\qquad
h^S_{k,\ell}=H_{\theta,\ell}([E_\theta(\bar x),e_1,\ldots,e_k])_{\mathrm{last}}.
\end{aligned}
\end{equation}
Each update feeds the preceding final-layer state back as a continuous input, retaining the question and earlier inputs \citep{hao2024coconut,wei2026simcot}. Thus $e_k$ denotes the recurrent input, whereas $h^S_{k,\ell}$ denotes a layer output. Updates share parameters and use no transition adapter. We align the final two layers, $\mathcal S=\{L-1,L\}$; implementation details are in Appendix~\ref{app:config}.

\textbf{Teacher--student pairing.} We pair the state at the end of teacher span $k$ with the student state after update $k$, for $1\leq k\leq m_i$. Direct alignment applies only to these valid pairs; the student always executes all $K$ updates, even when fewer teacher spans are available. Teacher spans follow the order of the reference solution. A span can contain several written steps or only part of a step.

Given this correspondence, we examine three choices in alignment supervision: what quantities to match (Targets), which updates receive direct supervision (Allocation), and in which representation space to compute the alignment loss (Space). We define each choice below; Appendix~\ref{app:supervision-form} provides a unified mathematical analysis.

\subsection{Targets}
\label{sec:span-targets}
We distinguish state matching from update matching, and measure updates from either the initial or the preceding state. This gives three target quantities: state targets (State), cumulative-update targets (Cumulative), and local-update targets (Local). For either teacher or student, indexed by $a\in\{T,S\}$, define
\begin{equation}\label{eq:target-quantities}
\begin{aligned}
t^{a,\mathrm{state}}_{k,\ell}&=h^a_{k,\ell},\\
t^{a,\mathrm{cum}}_{k,\ell}&=h^a_{k,\ell}-h^a_{0,\ell},\\
t^{a,\mathrm{local}}_{k,\ell}&=h^a_{k,\ell}-h^a_{k-1,\ell}=\Delta h^a_{k,\ell}.
\end{aligned}
\end{equation}
State targets match boundary representations. Cumulative and local targets instead match changes, both removing a trajectory-wide constant offset. Comparing these two difference targets distinguishes the effect of using state changes from that of matching individual updates. A local teacher target describes how its representation changes as it reads the next reasoning span in context.

When all valid updates are supervised in the same space, exact local matching and exact cumulative matching are equivalent: cumulative errors are prefix sums of local errors, and differences between consecutive cumulative errors recover each local error. The objectives differ in how they aggregate deviations from matching. If $\varepsilon_k=\Delta h_k^S-\Delta h_k^T$, the difference between the student's and teacher's cumulative targets at step $k$ is $\sum_{j\leq k}\varepsilon_j$: early errors enter multiple terms, and errors across updates can cancel or reinforce one another. Local targets compare adjacent changes directly while retaining recurrent backpropagation. Suppose the student's first update deviates from the teacher's but the second matches exactly. With the first update fixed, adjusting the second to offset the earlier error can lower the second cumulative loss while increasing the second local loss. Thus equivalent matching conditions need not yield equivalent learning signals. Appendix~\ref{app:temporal-coupling} derives this distinction. Section~\ref{sec:components} evaluates how the target choices affect task performance.

\subsection{Allocation}
\label{sec:allocation}
Even a loss applied only at the last valid update can affect earlier states through recurrent backpropagation. Allocation tests whether direct targets at intermediate updates improve learning beyond these propagated gradients. We define all-valid and last-valid supervision for a fixed choice of Targets and Space, and compare them using Local targets, with State targets as a supplementary control. Let $\mathcal A=\{(i,k):1\leq k\leq m_i\}$ be the valid pairs in a batch and $N=\sum_i m_i$. The allocation weights are
\begin{equation}
w^{\mathrm{all}}_{ik}=1,\qquad
w^{\mathrm{last}}_{ik}=m_i\,\mathbf1[k=m_i],\qquad 1\leq k\leq m_i.
\label{eq:allocation-weights}
\end{equation}
For $N>0$, both choices satisfy $\sum_k w_{ik}=m_i$, preserving each sample's total aggregation weight $m_i/N$. Last-valid supervision retains only the pair at $m_i$ from the all-valid objective. Given a per-pair, per-layer discrepancy $d_{ik\ell}$ for the selected Targets and Space, the alignment objective is
\begin{equation}
\mathcal L_{\mathrm{align}}(w)=\frac{1}{N|\mathcal S|}\sum_{(i,k)\in\mathcal A}w_{ik}\sum_{\ell\in\mathcal S}d_{ik\ell}.
\label{eq:allocation-reduction}
\end{equation}
For two valid spans, all-valid and last-valid weights are $(1,1)$ and $(0,2)$, respectively. The student executes all $K=3$ updates in both cases. This changes which updates receive direct targets while keeping recurrent computation fixed. A batch with no valid pairs contributes no alignment loss.

We fix the loss coefficients during training. In the controlled target and allocation comparisons, we match the initial alignment-gradient scale to the reference condition. Appendix~\ref{app:loss-averaging} gives the loss-reduction and calibration details.

\subsection{Space}
\label{sec:geometry}
The dimension and directions of the supervision space determine which teacher--student differences enter the alignment loss. For any choice of Targets, let $z^{S/T}_{ik\ell}=R^\top t^{S/T}_{ik\ell}$ be the projected targets. Full-space alignment uses $R=I_d$; subspace alignment uses an orthonormal basis $R\in\mathbb R^{d\times q}$, where $d$ is the hidden-state dimension and $q$ is the subspace dimension. Student states retain their full dimension throughout training and inference; projection is used only to compute the alignment loss.

\textbf{Supervision spaces.} We compare full-space alignment, a rank-$q$ random subspace, and a rank-$q$ answer subspace derived from training-answer output-weight rows. An additional teacher-PCA comparison uses $q$ principal directions of teacher state changes. Rank-matched comparisons examine direction selection, while full-space comparisons change both dimension and directions.

\textbf{Answer subspace construction.} Let $W^0$ be the base-model output weights before student training. Under this fixed linear readout, a hidden-state change $\Delta h$ changes token $v$'s score by $W^0[v,:]\Delta h$, motivating supervision along directions that affect answer-token scores. We select the rows $W_{\mathrm{ans}}$ corresponding to the aggregate training-answer vocabulary and subtract their mean row vector $\mu$. Centering removes the common mean of answer-token scores while preserving their pairwise differences. We then compute
\begin{equation}\label{eq:answer-basis}
A=\widetilde W_{\mathrm{ans}}=W_{\mathrm{ans}}-\mathbf1\mu^\top=U\Sigma V^\top,
\qquad B=V_{:,1:q},\quad q=32.
\end{equation}
The leading right singular vectors retain directions along which this fixed, centered readout is most sensitive to hidden-state changes. They define the answer-token subspace, or answer subspace for short, with $R=B$. Constructed once from the aggregate training-answer vocabulary, the basis is frozen and shared by all examples. Appendix~\ref{app:answer-basis} details vocabulary construction, and Appendix~\ref{app:readout-analysis} derives the approximation property for this fixed readout. Section~\ref{sec:space-comparison} tests how the choice of supervision space affects reasoning accuracy. Appendix~\ref{app:intermediate} tests whether transferring the answer-space component of an intermediate state can affect the next operation.

\subsection{ALUS: Answer-guided Local Update Supervision}
\label{sec:alus-instance}
\begin{figure}[!htbp]
\centering
\includegraphics[width=\linewidth]{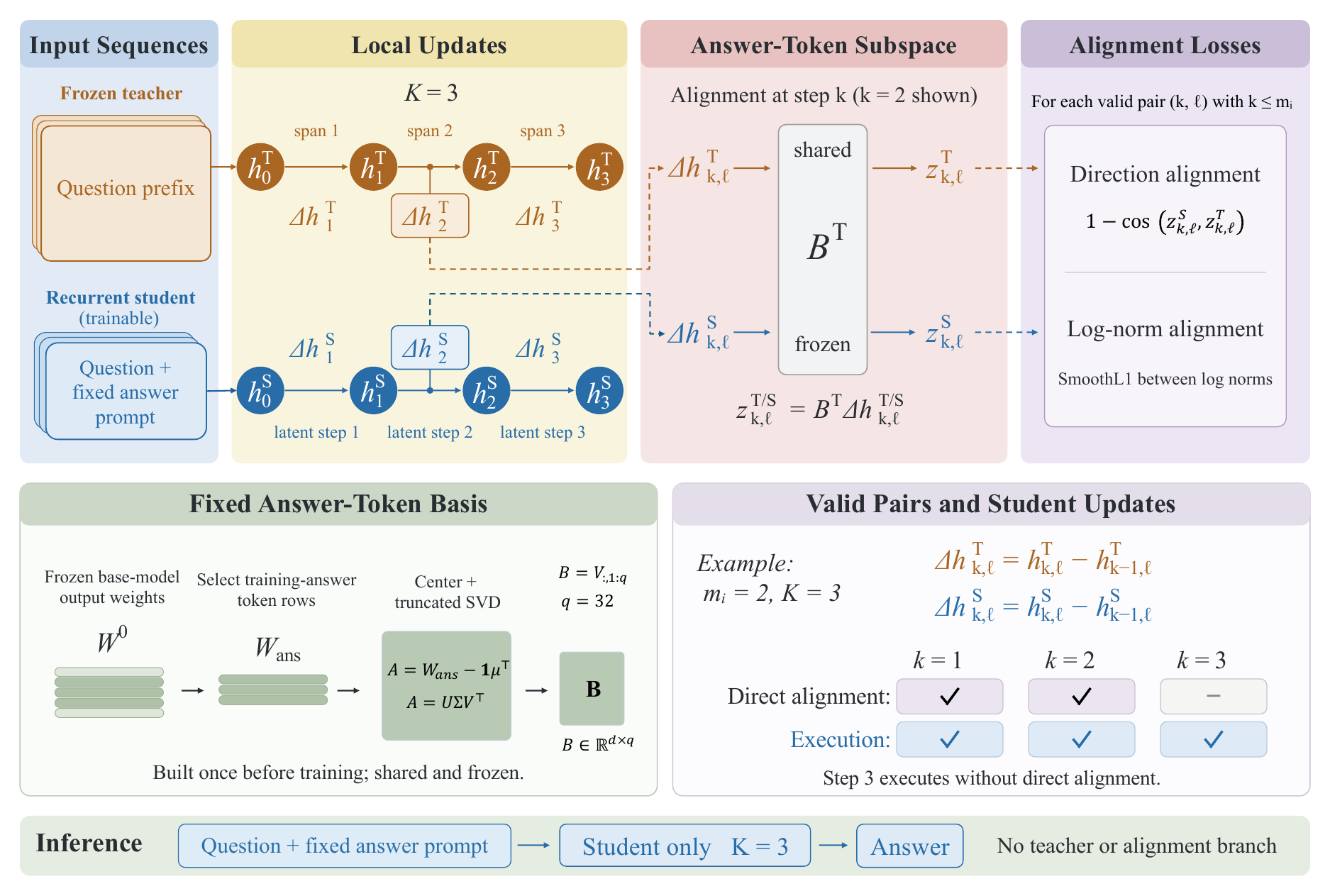}
\caption{\textbf{ALUS training and inference.} Local updates from the frozen teacher and student are projected through the same fixed answer basis $B$, constructed before training from centered training-answer output-weight rows. Direction and log-norm losses align every valid pair ($1\leq k\leq m_i$) at layers $L-1$ and $L$; the detail illustrates $k=2$. In the separate validity example, $m_i=2$ and $K=3$: only the first two updates receive direct alignment, while all three execute. Training also includes answer CE and reference-text CE in a separate branch of the same student. Inference retains only question encoding, $K$ student updates, and answer decoding.}
\label{fig:alus-method}
\end{figure}

ALUS aligns each valid student update with the corresponding teacher update in the answer subspace. It uses local-update targets, all-valid Allocation ($w=w^{\mathrm{all}}$), and the answer subspace ($R=B$). We compare the direction and magnitude of these projected updates and train the student jointly with the shared answer and reference-text objectives. Figure~\ref{fig:alus-method} shows the alignment and inference procedures.

\textbf{Direction and magnitude.} Matching direction alone leaves update magnitude unspecified. ALUS therefore uses cosine alignment for projected update directions and a log-norm loss for relative magnitudes; $\epsilon$ stabilizes the logarithms near zero. For each valid target pair and layer, let $z^{S/T}=B^\top\Delta h^{S/T}$, suppressing indices for clarity. We define
\begin{equation}\label{eq:alignment-discrepancies}
\begin{aligned}
d_{\mathrm{dir}}(z^S,z^T)&=1-\cos(z^S,z^T),\\
d_{\mathrm{norm}}(z^S,z^T)&=\operatorname{SmoothL1}\!\left(
\log(\|z^S\|+\epsilon),\log(\|z^T\|+\epsilon)\right).
\end{aligned}
\end{equation}
The main Targets, Allocation, and Space comparisons apply these discrepancies to the selected targets in their respective supervision spaces and aggregate them with the corresponding allocation weights. For ALUS, averaging each discrepancy over valid pairs and supervised layers, using Equation~\eqref{eq:allocation-reduction} with $w=w^{\mathrm{all}}$, gives $\mathcal L_{\mathrm{dir}}$ and $\mathcal L_{\mathrm{norm}}$. Appendix~\ref{app:implemented-losses} relates these terms to projected error and a fixed-readout bound.

\textbf{Joint training.} The alignment terms supplement answer cross-entropy (CE) $\mathcal L_{\mathrm{ans}}$ after recurrence and reference-text cross-entropy $\mathcal L_{\mathrm{ref}}$ on rationale tokens. The reference-text branch uses teacher forcing and updates the same student parameters. The complete training objective is
\begin{equation}\label{eq:joint-objective}
\mathcal L=\mathcal L_{\mathrm{ans}}+\mathcal L_{\mathrm{ref}}
+\lambda_{\mathrm{dir}}\mathcal L_{\mathrm{dir}}+\lambda_{\mathrm{norm}}\mathcal L_{\mathrm{norm}}.
\end{equation}
Loss coefficients and numerical settings are specified in Appendix~\ref{app:loss-averaging}.

\textbf{Inference.} Only question encoding, $K$ student updates, and answer decoding are retained. The teacher, reference-text branch, and alignment projection are used only during training.

\section{Experiments: Targets, Allocation, and Space}

\label{sec:evidence}\label{sec:setup}

We examine how Targets, Allocation, and Space affect reasoning accuracy within a shared student, then compare ALUS with adapted baselines. Further experiments extend the analysis to additional backbones, and nonnumeric answers.

\textbf{Experimental setup.} The main comparisons use GPT-2 (124M), rank-128 LoRA, and $K=3$ updates, trained on GSM8K-Aug and evaluated on the 1,319 GSM8K test questions with greedy decoding \citep{radford2019gpt2,hu2022lora,deng2023implicit,cobbe2021gsm8k}. We report means and sample standard deviations (SD) over three student seeds; accuracy differences are paired by seed and reported in percentage points (pp). Sections~\ref{sec:components}--\ref{sec:space-comparison} use ALUS---Local Targets, all-valid Allocation, and the answer subspace---as a common reference. Conditions shared across Tables~\ref{tab:target-comparison}--\ref{tab:method-comparison} reuse the same results. Training, loss calibration, and evaluation details are given in Appendix~\ref{app:config}; settings for the additional experiments are given in Appendix~\ref{app:additional-evaluations}.

\subsection{Targets: States, Cumulative Updates, and Local Updates}

\label{sec:components}\label{sec:where}

We first compare State, Cumulative, and Local Targets with all-valid Allocation and the answer subspace fixed. Cumulative and Local share offset invariance and exact matching conditions in this setting, but the former compares changes accumulated from the initial state, while the latter compares changes between consecutive states (Section~\ref{sec:span-targets}).

\input{tables/table_03.tex}

On GSM8K, local-update targets achieve $41.17\pm0.20\%$, exceeding State by 2.20 pp and Cumulative by 2.00 pp. On ProsQA, Local also leads Cumulative by 2.00 pp on average. Across these two tasks and Pythia-1B/GSM8K, Local outperforms Cumulative in all nine comparisons paired by seed (Tables~\ref{tab:target-comparison}, \ref{tab:pythia-complete}, and~\ref{tab:seed-differences}).

Consecutive cumulative targets share earlier updates, so the same error can affect supervision at both steps. To examine this connection, we measured the cosine similarity between direction errors at adjacent steps. At each of four checkpoints during warm-up on GPT-2/GSM8K, the mean similarity exceeded $0.50$ for Cumulative and was close to zero for Local, which aligns each update separately (Appendix~\ref{app:temporal-coupling}, Table~\ref{tab:adjacent-residuals}).

To test the role of stepwise pairing under Local, we cyclically shift the teacher targets among valid positions, holding the teacher-update vectors and ALUS loss coefficients fixed. Accuracy drops by 7.38 pp to $33.79\pm0.64\%$. In this setting, pairing teacher and student updates in their original step order improves the effectiveness of local-update supervision. Table~\ref{tab:component-seeds} gives the per-seed results.

\subsection{Allocation: Direct Supervision Across Updates}

\label{sec:when}

We test whether supervising all valid updates improves on supervising only the last valid update. With Local Targets fixed, we compare these two Allocation choices in the answer subspace and a rank-matched random subspace. Both retain the full sequence of student updates. We repeat the comparison with State targets as a supplementary control. Allocation weights are defined in Section~\ref{sec:allocation}.

\input{tables/table_02.tex}

For Local, extending supervision from the last valid update to all valid updates improves accuracy by 8.14 pp in the answer subspace and 1.26 pp in the random subspace (Table~\ref{tab:delta-interaction}). For State, the corresponding changes are $+9.07$ and $-2.35$ pp. Providing direct teacher targets to intermediate updates can improve reasoning accuracy even though earlier updates already receive gradients through recurrence. This gain is larger in the answer subspace. Appendix~\ref{app:allocation-details} provides per-seed results.

\subsection{Space: Dimension and Direction Selection}

\label{sec:space-comparison}

We examine whether supervision needs the full hidden space and which directions to use at a fixed dimension. With Local Targets and all-valid Allocation fixed, we compare the full hidden space, a rank-32 random subspace, and the rank-32 answer subspace.

\input{tables/table_space_main.tex}

The answer subspace improves accuracy over full-space alignment by 7.23 pp (Table~\ref{tab:space-main}). Thus, concentrating supervision on answer-related directions is more effective than supervising the full hidden space in this setting. At the same dimension of 32, the answer subspace also outperforms the random subspace by 5.89 pp. This rank-matched comparison shows that the choice of directions matters beyond the number of supervised dimensions.

Teacher PCA retains the directions of greatest variance in teacher updates. With a rank-32 basis constructed from these directions, the student achieves $34.39\pm0.38\%$ on GSM8K (\tablename~\ref{tab:basis-seeds}).

For the answer-token basis, we hold the rank at 32 and vary the fraction of training-answer token types retained. Mean GSM8K accuracy is 41.17\%, 39.95\%, 40.06\%, and 37.53\% at 100\%, approximately 75\%, approximately 50\%, and 0\% retention, respectively. At 0\%, we use an equal number of frequency-matched non-answer tokens to construct the basis.

A rank-32 basis constructed from all 50,257 GPT-2 tokens gives $35.38\pm1.29\%$ accuracy. Appendix~\ref{app:geometry} gives experimental settings and per-seed results.

\textbf{Intermediate reasoning in the answer subspace.} We use linear probes and subspace transfers on two-operation arithmetic problems to test whether answer-related directions carry information that the model can use in a later computation. With ALUS, linear probes recover the first result from the hidden state after each of the three updates on 90.37\% of test questions. We then transfer the answer-subspace component of the hidden state from one problem to another after the first update. The predicted hybrid answer applies the second operation of the recipient problem to the first result of the donor problem. Across 128 pairs, the model produces this answer 17.97\% of the time on average, compared with 0\% for each of three rank-matched random subspaces (Appendix~\ref{app:intermediate}).

\subsection[ALUS and Baseline Methods]{ALUS and Baseline Methods}

\label{sec:combined-performance}

We compare ALUS with no alignment and five adapted baselines in the same three-update student. No alignment retains answer and reference-text CE and removes only the alignment terms. Appendix~\ref{app:baseline-adaptation} gives the supervision mechanism and auxiliary-loss weight for each adapted baseline.

\input{tables/table_00.tex}

ALUS achieves $41.17\pm0.20\%$, the highest mean accuracy among the implicit conditions in Table~\ref{tab:method-comparison}. It outperforms no alignment by 8.31 pp and the strongest adapted baseline by 4.88 pp. ALUS and each adaptation had a validation budget of up to three configurations. We report complete Coconut and CODI systems separately because training and inference differ (Appendix~\ref{app:baseline-adaptation}). See Appendix~\ref{app:paired-statistics} for a summary of paired differences.

\textbf{Loss components.} Direction-only alignment reaches $39.83\pm1.16\%$ and log-norm-only alignment $33.26\pm1.35\%$, compared with $41.17\pm0.20\%$ for their combination in ALUS (Table~\ref{tab:loss-seeds}). The combined objective has the highest accuracy in all three seeds. At all three alignment weights tested, ALUS achieves higher mean accuracy than every adapted baseline in Table~\ref{tab:method-comparison} (Table~\ref{tab:alignment-weight-scale}).

\subsection{Additional Backbones and Tasks}

\label{sec:extensions}

We extend the GPT-2/GSM8K study to two additional backbones, Pythia-1B \citep{biderman2023pythia} and OPT-1.3B, and to nonnumeric reasoning. Table~\ref{tab:extension-efficacy} summarizes gains over no alignment.

\input{tables/table_extension_efficacy.tex}

\textbf{Additional backbones.}\label{sec:pythia-backbone} On GSM8K, ALUS improves over no alignment by 3.59 pp on Pythia-1B and 1.24 pp on OPT-1.3B, with positive gains in all three seeds on both backbones (Table~\ref{tab:extension-efficacy}). Table~\ref{tab:backbone-contrasts} compares the effects of Targets, Allocation, and Space on GPT-2 and Pythia-1B. Appendix~\ref{app:pythia-backbone} gives detailed results.

\input{tables/table_backbone_contrasts.tex}

\textbf{Nonnumeric reasoning.}\label{sec:prosqa} ProsQA \citep{hao2024coconut} tests reasoning about an entity's membership in named concepts. We construct the answer subspace from concept-answer tokens in the training set and retain the GPT-2 student. ALUS achieves the highest mean accuracy among the seven supervision conditions ($89.53\pm1.33\%$) and improves over no alignment by $8.07\pm3.30$ pp, with positive gains in all three seeds (Table~\ref{tab:extension-efficacy}). Appendix~\ref{app:prosqa} describes the protocol and summarizes the results for each condition.

\textbf{Numeric transfer.} Without further training, ALUS improves over no alignment by 7.87 pp on SVAMP, 6.88 pp on ASDiv, and 22.03 pp on MultiArith. These evaluations use examples with one normalizable numeric answer; Appendix~\ref{sec:ood} reports the subsets and results.

\section{Discussion and Conclusion}
\label{sec:discussion}
Our results show how Targets, Allocation, and Space shape supervision in implicit chain-of-thought models.

\textbf{Targets.} When all valid updates are supervised in the same space, local and cumulative updates have identical conditions for exact matching. Local targets constrain each change separately, so errors at different steps cannot cancel each other out as they can in a cumulative sum. Local targets yield higher mean accuracy than cumulative targets on both GSM8K and ProsQA. Cyclically shifting the teacher updates also reduces accuracy, highlighting the importance of pairing each student update with the corresponding teacher update.

\textbf{Allocation.} Even though gradients from the last valid update propagate to earlier states through recurrence, directly supervising intermediate updates in the answer subspace further improves reasoning accuracy. Explicit teacher targets for intermediate updates thus provide an additional benefit.

\textbf{Space.} With all valid local updates supervised, the answer subspace outperforms both full-space alignment and rank-matched random subspaces, showing the value of selecting answer-related directions. Transferring components of intermediate states across problems further shows that these directions can carry information that influences subsequent reasoning.

Guided by these findings, ALUS directly supervises each valid local update in the answer subspace without adding inference-time modules. Evaluations on Pythia-1B and OPT-1.3B and on nonnumeric reasoning extend the evidence beyond the main GPT-2/GSM8K setting. Together, these results establish supervision design as a practical way to improve implicit reasoning while retaining the same student architecture and recurrent computation within each comparison.

\section*{Limitations}
We study how supervision targets, allocation, and space affect implicit reasoning with a fixed budget of latent updates. Longer reasoning chains and more complex tasks may call for different ways of segmenting the teacher's reasoning and allocating supervision across student updates.

ALUS constructs its supervision subspace from tokens in the training answers. Our experiments cover numerical reasoning and a nonnumeric task with a finite set of answers. How to select directions that support subsequent reasoning in open-ended generation, where answers can take more varied forms, remains an open question.

\subsection*{Reproducibility Statement}
Sections~\ref{sec:method}--\ref{sec:setup} specify computation, training, and selection. Appendices provide per-seed results, paired controls, numeric transfer, timing, and mathematical proofs. Appendix~\ref{app:config} documents text construction, loss reduction, calibration, and scoring.

\subsection*{Statement on AI Use}
OpenAI Codex was used for literature review and retrieval, analysis of experimental results, manuscript editing, and English--Chinese translation. The authors are responsible for verifying references, interpreting experimental results, and the final content of the manuscript.

\begingroup\raggedright\urlstyle{same}\input{main.bbl}\endgroup
\clearpage
\appendix
\counterwithin*{table}{section}
\counterwithin*{figure}{section}
\renewcommand{\thetable}{\thesection\arabic{table}}
\renewcommand{\thefigure}{\thesection\arabic{figure}}
\input{appendix.tex}

\end{document}

%% file: authors.tex
\hypersetup{
  pdftitle={Supervision Mechanisms in Implicit Chain-of-Thought: Targets, Allocation, and Space},
  pdfauthor={Zhenglin Cai, Ju Zhang}
}
\author{%
  {\large\bfseries Zhenglin Cai}\textsuperscript{1}\qquad {\large\bfseries Ju Zhang}\textsuperscript{2,*}\\[4pt]
  \textsuperscript{1}University of Science and Technology of China\\
  \textsuperscript{2}Technical College for the Deaf, Tianjin University of Technology, Tianjin, 300384, China.\\[3pt]
  {\textsuperscript{1}\href{mailto:caizh0913@mail.ustc.edu.cn}{\small\textnormal{caizh0913@mail.ustc.edu.cn}}\qquad
   \textsuperscript{2}\href{mailto:juzhang@email.tjut.edu.cn}{\small\textnormal{juzhang@email.tjut.edu.cn}}\qquad
   \textsuperscript{*}\small Corresponding~author}%
}

%% file: tables/table_03.tex
\begin{table}[!htbp]
\caption{\textbf{Comparison of supervision targets in the GPT-2 student.} All valid updates receive supervision in the task's rank-32 answer subspace. We report accuracy (\%, mean $\pm$ sample SD over seeds 11--13). Invariance is to adding a constant offset $b$ to all states of a trajectory.}
\label{tab:target-comparison}
\centering\normalsize
\begingroup
\setlength{\tabcolsep}{4pt}
\renewcommand{\arraystretch}{1}
\begin{tabular}{lcccc}
\toprule
\textbf{Target} & \textbf{Quantity} & \textbf{Offset invariant} & \textbf{GSM8K} & \textbf{ProsQA}\\
\midrule
State & $h_k$ & No & $38.97\pm0.67$ & $88.47\pm2.00$\\
Cumulative & $h_k-h_0$ & Yes & $39.17\pm0.88$ & $87.53\pm1.03$\\
\rowcolor{alusblue}
\textbf{Local (ALUS)} & $h_k-h_{k-1}$ & Yes & $\mathbf{41.17}\pm0.20$ & $\mathbf{89.53}\pm1.33$\\
\bottomrule
\end{tabular}
\endgroup
\end{table}

%% file: tables/table_02.tex
\begin{table}[!htbp]
\caption{\textbf{Target, allocation, and subspace on GPT-2/GSM8K.} Accuracy (\%, mean $\pm$ sample SD) and paired differences (pp) across seeds 11--13. Both spaces have rank 32.}
\label{tab:delta-interaction}
\centering\normalsize
\setlength{\tabcolsep}{5pt}
\begin{tabular}{llccc}
\toprule
\textbf{Allocation} & \textbf{Space} & \textbf{Local} & \textbf{State} & \textbf{Local $-$ State (pp)}\\
\midrule
Last-valid & Answer & $33.03\pm1.41$ & $29.90\pm0.94$ & $+3.13$\\
           & Random & $34.02\pm0.46$ & $37.93\pm0.18$ & $-3.92$\\
\midrule
All-valid & Answer & \cellcolor{alusblue}$\mathbf{41.17}\pm0.20$ & $38.97\pm0.67$ & $+2.20$\\
          & Random & $35.28\pm0.95$ & $35.58\pm1.03$ & $-0.30$\\
\bottomrule
\end{tabular}
\end{table}

%% file: tables/table_space_main.tex
\begin{table}[!htbp]
\caption{\textbf{Space on GPT-2/GSM8K.} Targets are local updates and Allocation is all-valid. All conditions use the direction/log-norm objective and valid-pair aggregation. Accuracy is mean $\pm$ sample SD over three seeds.}
\label{tab:space-main}
\centering\normalsize
\begingroup
\setlength{\tabcolsep}{4pt}
\renewcommand{\arraystretch}{1}
\begin{tabular}{ccc}
\toprule
\textbf{Space} & \textbf{Dimension} & \textbf{Accuracy (\%)}\\
\midrule
Full space & $d$ & $33.94\pm1.21$\\
Random subspace & 32 & $35.28\pm0.95$\\
Teacher PCA subspace & 32 & $34.39\pm0.38$\\
\midrule
\rowcolor{alusblue}
\textbf{Answer subspace (ALUS)} & 32 & $\mathbf{41.17}\pm0.20$\\
\bottomrule
\end{tabular}
\endgroup
\end{table}

%% file: tables/table_00.tex
\begin{table}[!htbp]
\caption{\textbf{ALUS and baseline methods on GPT-2/GSM8K.} No alignment, the five adapted baselines, and ALUS share the three-update student, training data, number of updates, and answer/reference-text CE. Adaptation details appear in Appendix~\ref{app:baseline-adaptation}. Explicit CoT is a separate reference. Accuracy is mean $\pm$ sample SD over three seeds.}
\label{tab:method-comparison}
\centering\normalsize
\begingroup
\setlength{\tabcolsep}{4pt}
\renewcommand{\arraystretch}{1}
\begin{tabular}{c>{\centering\arraybackslash}p{0.44\linewidth}c}
\toprule
\textbf{Method} & \textbf{Supervision signal} & \textbf{Accuracy (\%)}\\
\midrule
Explicit CoT & Rationale and answer tokens & $46.25\pm0.86$\\
\midrule
No alignment & Answer and reference-text CE only & $32.85\pm1.36$\\
\addlinespace[3pt]
CODI adaptation & Pre-answer hidden state & $34.52\pm2.85$\\
LoRi adaptation & Trajectory statistics and answer anchor & $34.62\pm0.70$\\
SIM-CoT adaptation & Step-level text reconstruction & $36.29\pm0.92$\\
SPOT adaptation & State-to-span alignment & $34.12\pm1.22$\\
KaVa adaptation & Compressed teacher key/value cache & $33.94\pm1.62$\\
\midrule
\rowcolor{alusblue}
\textbf{ALUS} & Local updates in the answer subspace & $\mathbf{41.17}\pm0.20$\\
\bottomrule
\end{tabular}
\endgroup

\end{table}

%% file: tables/table_extension_efficacy.tex
\begin{table}[!htbp]
\caption{\textbf{ALUS versus no alignment across backbones and tasks.} Each pair shares the student, data, optimization budget, and CE terms. Gains use unrounded three-seed means.}
\label{tab:extension-efficacy}
\centering\normalsize
\begingroup
\setlength{\tabcolsep}{4pt}
\renewcommand{\arraystretch}{1}
\begin{tabular}{ccc>{\columncolor{alusblue}}cc}
\toprule
\textbf{Backbone} & \textbf{Task} & \multicolumn{2}{c}{\textbf{Mean accuracy (\%)}} & \textbf{Gain (pp)}\\
\cmidrule(lr){3-4}
 & & No alignment & \textbf{ALUS} & \\
\midrule
GPT-2 & GSM8K & 32.85 & \textbf{41.17} & $+8.31$\\
Pythia-1B & GSM8K & 22.95 & \textbf{26.54} & $+3.59$\\
OPT-1.3B & GSM8K & 31.29 & \textbf{32.52} & $+1.24$\\
GPT-2 & ProsQA & 81.47 & \textbf{89.53} & $+8.07$\\
\bottomrule
\end{tabular}
\endgroup
\end{table}

%% file: tables/table_backbone_contrasts.tex
\begin{table}[!htbp]
\caption{\textbf{Supervision choices on GSM8K.} Each row varies one ALUS choice and fixes the other two. We report mean $\pm$ sample SD of paired gains across three seeds.}
\label{tab:backbone-contrasts}
\centering\normalsize
\begingroup
\setlength{\tabcolsep}{4pt}
\renewcommand{\arraystretch}{1}
\begin{tabular}{cccc}
\toprule
\textbf{Choice} & \textbf{Contrast} & \multicolumn{2}{c}{\textbf{Accuracy gain (pp)}}\\
\cmidrule(lr){3-4}
 & & \textbf{GPT-2} & \textbf{Pythia-1B}\\
\midrule
Targets & Local $-$ State & $2.20\pm0.61$ & $2.22\pm0.19$\\
 & Local $-$ Cumulative & $2.00\pm0.83$ & $1.97\pm1.62$\\
\addlinespace[3pt]
Allocation & All-valid $-$ last-valid & $8.14\pm1.44$ & $1.47\pm0.44$\\
\addlinespace[3pt]
Space & Answer $-$ random & $5.89\pm1.01$ & $2.25\pm0.27$\\
\bottomrule
\end{tabular}
\endgroup
\end{table}

%% file: appendix.tex
\section*{Appendix Overview}
The appendices provide implementation details, the mathematical analysis supporting Section~\ref{sec:method}, and complete tables for the main supervision comparisons. Supplementary evaluations follow.

\begin{itemize}\setlength{\itemsep}{0pt}\setlength{\parskip}{0pt}
\item Appendix~\ref{app:config}: experimental settings, teacher targets, and objective adaptations.
\item Appendix~\ref{app:theory}: matching conditions, error aggregation, and supervision-space analysis.
\item Appendix~\ref{app:perseed}: GPT-2 results organized by Targets, Allocation, Space, and ALUS comparisons.
\item Appendix~\ref{app:additional-evaluations}: Pythia-1B and OPT-1.3B, ProsQA, numeric transfer, and inference and training cost.
\item Appendix~\ref{app:new-analyses}: intermediate arithmetic results and paired accuracy comparisons.

\end{itemize}
\renewcommand{\sd}[1]{\ensuremath{\,\pm #1}}
\renewcommand{\arraystretch}{1}
\clubpenalty=10000\widowpenalty=10000
\section{Experimental and Implementation Details}
\label{app:config}\label{app:experiment-details}
\subsection{Data and Evaluation}\label{app:data-evaluation}
GSM8K-Aug contains 385,620 records. After trimming question text, we group identical questions, remove two conflicting-answer records, and split with seed 11 into 347,056 training and 38,562 validation records. We select checkpoints by numeric accuracy on a fixed 2,048-example validation subset. Final evaluation uses all 1,319 GSM8K test questions, raw prompts, greedy decoding, a 128-token cap, and normalized numeric exact match. GPT-2 validation uses a 16-token cap; Pythia-1B uses 128.

The validation-based checkpoint rule and held-out test evaluation apply throughout unless a task-specific protocol is stated. No-alignment students retain answer and reference-text CE and set both alignment weights to zero.

\subsection{Student Training}
Table~\ref{tab:training-settings} summarizes GSM8K training. GPT-2 applies LoRA to attention and feed-forward projections. Each backbone has its own frozen CoT-SFT teacher and answer basis; paired conditions share initialization and teacher. Dropout masks are reused along recurrent trajectories. Reference-text CE uses text with the final reasoning step removed. Pythia-1B uses LoRA scaling coefficient 128 and the same continuous-input rule as GPT-2, with the first input given by the final-layer prefix state.

\input{tables/table_training_settings.tex}
Student continuous inputs use consecutive position IDs after the unpadded prefix: for prefix length $n$, $e_k$ occupies zero-based position $n+k-1$. Position IDs count valid tokens, so left padding does not shift them.

\subsection{Teacher Prefixes and Basis Construction}
\label{app:text-prefix}\label{app:answer-basis}
We truncate each teacher rationale immediately before the earliest literal match to a recognized numeric form of the training answer, preferring longer matches at tied locations. Integer forms include plain, comma-separated, and limited decimal variants (e.g., 1200, 1,200, 1200.0, 1200.00); nonintegers use floating-point string forms. Adjacent-digit boundaries exclude 12 within 120 but can match 12 at the start of 12.5. If no match is found, we retain the rationale; questions and answer labels remain unchanged.

Truncation precedes segmentation. When at least $K$ steps remain, we merge them evenly into $K$ spans; shorter rationales are divided by whitespace tokens. Empty trailing spans reuse the preceding boundary and are masked out. At $K=3$, the numbers of training examples with 0/1/2/3 valid spans are 78/73,259/126,252/147,467; empty-prefix examples still contribute both CE objectives. The same retained prefixes supply SIM-CoT reconstruction labels and teacher PCA.

Tokenizing training answers both with and without a leading space yields 1,598 GPT-2 tokens and 1,836 Pythia-1B tokens. We center the corresponding output-weight rows at initialization and take the leading 32 right singular vectors. The basis is frozen and shared across examples, using training-answer vocabulary only.

\subsection{Loss Reduction and Calibration}
\label{app:loss-averaging}
ALUS, the Targets comparisons, the loss-component ablations, and the Allocation--Space comparisons average losses over layers and valid sample/span pairs (\texttt{active\_slot\_mean}). Thus samples with more valid spans have greater alignment weight. Empty-prefix samples contribute no alignment. Pair averaging is performed within each device microbatch before gradient accumulation and synchronization.

The main ALUS setting uses direction/log-norm coefficients $(4.0,0.8)$, log stabilizer $10^{-6}$, cosine norm floor $10^{-8}$, and SmoothL1 threshold 1. A batch without valid pairs has zero alignment loss. Coefficients are development settings; test scores select neither coefficients nor checkpoints.

For the gradient-matched GPT-2 comparisons, alignment gradients are measured before training on 2,048 fixed training examples: eight batches of 256, each emulated by four microbatches of 64 with distributed averaging. Each condition is rescaled by $g_{\rm ref}/g_c$, where $g_c$ is its median alignment-gradient norm, and the coefficients are then frozen. The Local-Targets Allocation--Space comparison uses $g_{\rm ref}=0.3166423187$. Table~\ref{tab:alignment-coefficients} lists the fixed coefficients for both backbones. Answer and reference-text CE retain weight 1.

\input{tables/table_alignment_coefficients.tex}
For the Pythia-1B Targets comparison, Local retains coefficients $(4.0,0.8)$; State and Cumulative are calibrated separately for each seed against the Local initial alignment-gradient norm, with coefficients fixed thereafter.

On GSM8K, the cyclic shift, frequency-matched non-answer basis, bases retaining approximately 50\% and 75\% of the answer token types (Table~\ref{tab:gsm-vocab-coverage}), and full-vocabulary basis use $(4.0,0.8)$. Appendix~\ref{app:baseline-adaptation} gives the adapted baseline weights.

\subsection{Baseline Adaptations}
\label{app:baseline-adaptation}\label{app:budget}
\textbf{Controlled comparison.} Table~\ref{tab:method-comparison} compares training objectives in a shared GPT-2 student. We fix the GSM8K-Aug split, answer and reference-text CE, and number of optimizer updates. Methods that use teacher representations share the same frozen teacher. We train for 40 epochs with an effective batch size of 256 and select checkpoints by accuracy on the same 2,048 validation examples (Appendix~\ref{app:data-evaluation}). Table~\ref{tab:adaptation-scope} lists the supervision retained and the changes made for each baseline.

\input{tables/table_baseline_adaptations.tex}

\textbf{Calibration and validation tuning.} Where applicable, we calibrate the initial alignment gradient on training examples (Appendix~\ref{app:loss-averaging}). We select method-specific hyperparameters on the validation set, allowing up to three candidate configurations each for ALUS and the five adapted baselines. We tested three learning rates for ALUS and three decoder learning rates for SIM-CoT. We detail the selected baseline configurations below and report all SIM-CoT candidates in Table~\ref{tab:simcot-selection}.

\textbf{CODI.} We use teacher distillation at a single pre-answer boundary with loss weight 14.535718.

\textbf{LoRi.} We pool teacher state changes to construct a shared rank-32 PCA space in which we match trajectory means, covariance, and an endpoint anchor. These three terms have equal weights, with a calibrated overall coefficient of 0.052562.

\textbf{SIM-CoT.} We reconstruct retained spans with a separate 124,439,808-parameter GPT-2 decoder, initialized from the same base model with tied embeddings and no decoder LoRA. The reconstruction loss has weight 1.381607. On seed 11, the stability check requires finite losses and gradients and a mean validation accuracy over the last five epochs of at least 80\% of the best value in that run. Among the stable candidates, $10^{-4}$ gives the highest validation accuracy. We remove the decoder at inference.

\input{tables/table_simcot_selection.tex}

\textbf{SPOT.} We map each student state and its corresponding teacher-span state set to probability-weighted embeddings using frozen vocabulary parameters. Uniform teacher mass and one student state per span reduce transport to mean normalized squared distance. The span-alignment loss uses the SPOT default weight of 1. Entropy regularization is 0.0025, and each teacher span retains at most 256 tokens.

\textbf{KaVa.} The KV SmoothL1 loss has weight 1. We use R-KV selection \citep{cai2025rkv} as adapted for distillation by \citet{kuzina2025kava}: each layer/head selects up to three teacher-prefix positions using 0.1 attention importance plus 0.9 key diversity, sorts them, and matches student slots. Targets exclude question/answer/padding positions, while importance uses training-answer queries including EOS. Loss averages valid elements, keys/values, and the final two layers without standard-deviation normalization. Empty prefixes contribute no KV loss.

\textbf{Complete systems.} Table~\ref{tab:system-references} reports results for each system under its own protocol to provide context for the controlled comparison in Table~\ref{tab:method-comparison}.

\input{tables/table_system_references.tex}

For CODI, we evaluated \href{https://huggingface.co/zen-E/CODI-gpt2/tree/fd641b3d3edc59e4f534b55588e906588c9e36bb}{\texttt{zen-E/CODI-gpt2} (revision \texttt{fd641b3d3edc})} with its projector on all 1,319 GSM8K questions. We used greedy decoding, batch size one, a 256-token cap, and the CODI parser, which removes commas and extracts the last number.

\par
\begingroup
\setlength{\intextsep}{8pt plus 2pt minus 2pt}
\setlength{\textfloatsep}{12pt plus 2pt minus 2pt}
\input{theory.tex}
\par
\section{GPT-2 Supervision Results}
\label{app:perseed}
The following tables report results for student seeds 11--13. SD denotes the sample standard deviation; paired differences use the same seed. Repeated ALUS references reuse the same results. Compact condition labels use State, Cumulative, and Local for the target quantities; all-valid and last-valid for Allocation; and answer, random, and full space for Space.

\subsection{Targets and Teacher--Student Pairing}
\label{sec:method-ablation}
Table~\ref{tab:component-seeds} compares target quantities with all-valid Allocation and the answer subspace. The cyclic-shift condition preserves the teacher update vectors while changing which student update each vector supervises.

\input{tables/table_supp_components.tex}

\subsection{Allocation and Space under Different Supervision Targets}
\label{app:allocation-details}\label{app:local-factorial}\label{app:fixed-final}
Table~\ref{tab:followup-seeds} reports results by seed across choices of Allocation and Space. The first five rows use Local and the last four use State. Last-valid supervision preserves the same final valid update and the total weight assigned to each example.

In the answer subspace, extending supervision from the last valid position to all valid positions improves accuracy by 8.14 pp for Local and 9.07 pp for State. Both gains exceed the corresponding gains in the random subspace.

\input{tables/table_23.tex}
\subsection{Supervision-Space Comparisons}
\label{app:geometry}
\textbf{Supervision bases.} Table~\ref{tab:basis-seeds} compares four rank-32 bases derived from training-answer tokens, teacher PCA, frequency-matched non-answer tokens, and the full GPT-2 vocabulary.

\input{tables/table_basis_vocabularies.tex}

\textbf{GSM8K vocabulary coverage.} We fix the subspace rank at 32 and measure retention against the 1,598 distinct token types in the training answers. The two reduced vocabularies retain 801 and 1,201 of these types, or approximately 50\% and 75\%, respectively. At 0\% retention, we use 1,598 frequency-matched non-answer types. All students decode from the full vocabulary.
\input{tables/coverage_revision.tex}

With a leading space before each test answer, the two reduced vocabularies cover 694 and 1,042 of 1,462 token occurrences and fully cover 593 (44.96\%) and 915 (69.37\%) of the 1,319 answers, respectively. At approximately 50\% retention, accuracy is 42.66\% on the 593 questions with fully covered answers and 37.92\% on the other 726.

\textbf{Rank sensitivity.} Table~\ref{tab:gsm-rank-sensitivity} reports cumulative explained variance and GSM8K accuracy at five ranks. Rank 32 corresponds to the main experiment in Table~\ref{tab:space-main}. Explained variance increases monotonically with rank, whereas accuracy varies nonmonotonically. In the rank sweep, mean accuracy is higher at 16 and 64 than at 8 and 128.
\input{tables/table_rank_sensitivity.tex}

\subsection{ALUS Loss Components}
\textbf{Alignment components.} Table~\ref{tab:loss-seeds} separates the direction and log-norm terms while retaining the ALUS target, allocation, and space. Single-component losses use the calibration in Appendix~\ref{app:loss-averaging}.

\input{tables/table_loss_components.tex}
\textbf{Alignment strength.} We scale the direction and log-norm weights together, preserving their ratio. The default weights yield the highest mean accuracy among the three settings (Table~\ref{tab:alignment-weight-scale}).
\input{tables/table_alignment_weight_scale.tex}

\section{Additional Evaluations}
\label{app:additional-evaluations}
\subsection[Pythia-1B and OPT-1.3B]{Pythia-1B and OPT-1.3B}
\label{app:pythia-backbone}
Table~\ref{tab:pythia-complete} combines the Targets, Allocation--Space, and no-alignment comparisons. Each contrast is paired by seed. Tests use batch size 16 and the numeric-answer scoring in Appendix~\ref{app:data-evaluation}; the coefficients in Appendix~\ref{app:loss-averaging} remain fixed during training.

\input{tables/table_pythia_complete.tex}
With all-valid Allocation and the answer subspace, Local exceeds State by $2.22\pm0.19$ pp and Cumulative by $1.97\pm1.62$ pp in paired differences, positive in all three seeds. ALUS reaches $26.54\pm0.15\%$, compared with $22.95\pm0.36\%$ without alignment, a 3.59-pp difference in mean accuracy. We compute all paired differences before rounding.

On OPT-1.3B, we compare ALUS and no alignment with three student updates. Paired gains are positive for all three seeds and average 1.24 pp (\tablename~\ref{tab:opt-gsm-seeds}).
\input{tables/table_opt_gsm_seeds.tex}

\subsection{ProsQA}
\label{app:prosqa}
\textbf{Data and scoring.} We use the official ProsQA train/validation/test files released with Coconut \citep{hao2024coconut}: 17,886/300/500 examples, without regeneration or resplitting. Each question asks whether an entity belongs to one of two named concepts. The teacher is a separately trained GPT-2 CoT model selected on validation accuracy. Test evaluation uses greedy generation capped at 32 tokens. The parser reads the last complete claim about the queried entity and accepts only one of the question's two concepts.

\textbf{Seven matched supervision conditions.} Table~\ref{tab:prosqa-factorial} crosses all-valid versus last-valid Allocation with rank-32 answer versus random subspaces under Local Targets. State and Cumulative Targets use all-valid/answer supervision; full-space alignment uses Local/all-valid supervision. The answer basis uses only training concept-answer tokens, and both rank-32 bases are frozen before training. All conditions share the teacher, official split, three recurrent updates, answer and reference-text CE, rank-128 LoRA, 40 epochs, and eight GPU workers with per-worker batch size 16 and no gradient accumulation. Alignment coefficients are calibrated on fixed training batches to match the initial auxiliary gradient scale. Each of the 21 checkpoints is selected by validation accuracy before evaluation on all 500 official test questions.

\input{tables/table_prosqa_factorial.tex}
ALUS achieves the highest mean accuracy among the seven conditions (Table~\ref{tab:prosqa-factorial}). With all valid positions supervised in the answer subspace, Local exceeds Cumulative by 2.00 pp on average. For Local in the answer subspace, extending supervision from the last valid position to all valid positions improves mean accuracy by 2.93 pp.

\textbf{Matched no-alignment comparison.} The no-alignment student in the last row of Table~\ref{tab:prosqa-factorial} shares the teacher-derived reference text, initialization, data, recurrence, and training budget with ALUS. Both students use unit weights for answer and reference-text CE. We set both alignment coefficients to zero for the control. We select checkpoints by validation accuracy for each seed and evaluate with batch size 16. Table~\ref{tab:seed-differences} reports the paired accuracy differences.

\textbf{Vocabulary source.} The training answers cover all 38 answer concepts in the test set. Table~\ref{tab:prosqa-vocab-source} compares two rank-32 bases constructed from training-answer tokens and the full GPT-2 vocabulary. Mean accuracy is 1.20 pp higher with the answer-token basis.
\input{tables/prosqa_vocabulary_revision.tex}

\subsection{Numeric Distribution Shift}
\label{sec:transfer-cost}\label{sec:ood}
Without further training, we evaluate examples with one normalizable numeric answer: 1,000/1,000 SVAMP \citep{patel2021svamp}, 2,098/2,305 ASDiv \citep{miao2020asdiv}, and 174/174 in the fixed MultiArith test split \citep{roy2015multiarith}. Table~\ref{tab:a6-ood} reports the results.

\input{tables/table_10.tex}
\subsection[Inference and Training Cost]{Inference and Training Cost}
\label{app:inference-cost}
ALUS adds no trainable alignment parameters; its frozen basis stores 24,576 coefficients for GPT-2 and 65,536 for Pythia-1B. In the main evaluation, ALUS and explicit CoT decode 1.24 and 27.05 tokens on average, at 41.17\% and 46.25\% accuracy. On PPU-ZW810E with PyTorch 2.9.0/BF16, optimized ALUS has batch-1 latency $97.34\pm0.31$ ms and batch-32 throughput $192.85\pm0.90$ examples/s across three seeds; explicit CoT seed 11 takes 482.69 ms and 23.38 examples/s. Batch-32 peak allocated memory is 0.522 versus 0.717 GB.

Timing covers all 1,319 questions, greedy decoding up to 128 tokens, five warm-up batches, and three synchronized repetitions; recurrence and decoding are included, input preparation and parsing excluded. ALUS recomputes the prefix without an answer KV cache.

\textbf{Training cost.} Table~\ref{tab:training-update-cost} compares time per optimizer update and peak allocated memory on one RTX 5090. Both students use the same GSM8K examples, gradient checkpointing, BF16 precision and four microbatches of 64 per update. The no-alignment student retains reference-text CE. ALUS timings include the frozen teacher forward pass, which averages 0.133 seconds per update.
\input{tables/training_cost_revision.tex}

\par
\endgroup
\input{diagnostics_revision.tex}

%% file: tables/table_training_settings.tex
\begin{table}[!htbp]\setlength{\tabcolsep}{4pt}
\centering\normalsize
\caption{\textbf{GSM8K student training settings.} Appendix~\ref{app:additional-evaluations} gives details for OPT-1.3B and for ProsQA.}
\label{tab:training-settings}
\fitwidth{\begin{tabular}{ccc}
\toprule
\textbf{Setting} & \textbf{GPT-2} & \textbf{Pythia-1B}\\
\midrule
Training epochs & 40 & 40\\
Effective batch size & 256 & 256\\
LoRA rank & 128 & 64\\
Backbone/LoRA learning rate & $3\times10^{-3}$ & $2\times10^{-4}$\\
Recurrent updates & $K=3$ & $K=3$\\
Supervised layers & $L-1,L$ & $L-1,L$\\
Answer-basis rank & 32 & 32\\
Student seeds & 11--13 & 11--13\\
\bottomrule
\end{tabular}}
\end{table}

%% file: tables/table_alignment_coefficients.tex
\begin{table}[!htbp]
\centering\normalsize
\caption{\textbf{GSM8K alignment coefficients.} Each row uses a fixed pair of direction and log-norm weights across seeds 11--13. The ratio is $5:1$ before rounding.}
\label{tab:alignment-coefficients}
\setlength{\tabcolsep}{5pt}
\begin{tabular}{llllrr}
\toprule
\textbf{Backbone} & \textbf{Target} & \textbf{Allocation} & \textbf{Space} & $\boldsymbol{\lambda_{\rm dir}}$ & $\boldsymbol{\lambda_{\rm norm}}$\\
\midrule
GPT-2 & Local & All-valid & Answer & 4.000000 & 0.800000\\
      &       & All-valid & Random & 3.369537 & 0.673907\\
      &       & Last-valid & Answer & 2.283545 & 0.456709\\
      &       & Last-valid & Random & 1.239005 & 0.247801\\
\addlinespace[3pt]
      & State & All-valid & Answer & 13.065956 & 2.613191\\
      &       & All-valid & Random & 10.868899 & 2.173780\\
      &       & Last-valid & Answer & 12.577148 & 2.515430\\
      &       & Last-valid & Random & 15.239814 & 3.047963\\
\addlinespace[3pt]
      & Cumulative & All-valid & Answer & 3.705298 & 0.741060\\
\midrule
Pythia-1B & Local & All-valid & Answer & 4.000000 & 0.800000\\
          &       & All-valid & Random & 1.986049 & 0.397210\\
          &       & Last-valid & Answer & 1.687351 & 0.337470\\
          &       & Last-valid & Random & 2.238675 & 0.447735\\
\bottomrule
\end{tabular}
\end{table}

%% file: tables/table_baseline_adaptations.tex
\begin{table}[H]
\centering
\caption{\textbf{How we adapt each supervision objective.} All five adaptations use three continuous student updates. The last column lists changes relative to the original systems.}
\label{tab:adaptation-scope}
\setlength{\tabcolsep}{4pt}
\renewcommand{\arraystretch}{1.12}
\begin{tabular}{@{}l>{\raggedright\arraybackslash}p{0.34\linewidth}>{\raggedright\arraybackslash}p{0.48\linewidth}@{}}
\toprule
\textbf{Method} & \textbf{Supervision retained} & \textbf{Changes for the shared student}\\
\midrule
CODI & Distillation at the pre-answer boundary & Use the frozen teacher and shared recurrence without the original projector.\\
\addlinespace[2pt]
LoRi & Trajectory means, covariance, and an endpoint anchor & Use a shared rank-32 PCA basis of teacher updates in place of Tucker factors derived from rationale states.\\
\addlinespace[2pt]
SIM-CoT & Span reconstruction through a trainable decoder & Use the shared prefix truncation and span boundaries. Tune the decoder learning rate with the student rate fixed.\\
\addlinespace[2pt]
SPOT & State-to-span alignment with a frozen output head & Omit hybrid text and pause inputs, SpanDrop, and rejection-sampled fine-tuning.\\
\addlinespace[2pt]
KaVa & R-KV selection and matching of teacher keys and values & Omit Jacobi decoding, projection modules, and shared-model self-distillation.\\
\bottomrule
\end{tabular}
\end{table}

%% file: tables/table_simcot_selection.tex
\begin{table}[H]
\centering
\caption{\textbf{Decoder learning rate for the SIM-CoT adaptation.} The scores are validation accuracies on seed 11. The SIM-CoT adaptation in Table~\ref{tab:method-comparison} uses the selected rate for all three seeds.}
\label{tab:simcot-selection}
\setlength{\tabcolsep}{6pt}
\begin{tabular}{lcl}
\toprule
\textbf{Decoder learning rate} & \textbf{Validation accuracy (\%)} & \textbf{Selection}\\
\midrule
\rowcolor{alusgray}
$10^{-4}$ & 68.02 & Selected\\
$3\times 10^{-4}$ & 67.58 & Passed stability check\\
$3\times 10^{-3}$ & \textemdash & Failed stability check\\
\bottomrule
\end{tabular}
\end{table}

%% file: tables/table_system_references.tex
\begin{table}[H]
\centering
\caption{\textbf{GSM8K results under different system protocols.} Coconut uses the score reported by \citet[Table~1]{hao2024coconut}. We evaluated a released CODI checkpoint \citep{shen2025codi}. For ALUS we report the mean and sample SD over three seeds.}
\label{tab:system-references}
\setlength{\tabcolsep}{5pt}
\begin{tabular}{llcc}
\toprule
\textbf{System} & \textbf{Source} & \textbf{Latent updates} & \textbf{Accuracy (\%)}\\
\midrule
Coconut & Published, 50-epoch curriculum & 6 & $34.1\pm1.5$\\
CODI & One released checkpoint & 6 & $42.00$\\
\midrule
ALUS & Shared student, 40 epochs & 3 & $41.17\pm0.20$\\
\bottomrule
\end{tabular}
\end{table}

%% file: theory.tex
\section{Mathematical Analysis}
\label{app:theory}
We analyze target matching and error aggregation, the answer subspace under a fixed readout, and the losses used in training. Squared error provides an analytic reference; the final subsection connects the direction/log-norm objective to projected error.
\subsection{A Unified Representation of Supervision}\label{app:supervision-form}
We use a squared-error form to analyze the roles of the three supervision choices. For one sample and layer, write $m=m_i$ and suppress the sample and layer indices. Stack the teacher or student boundary states as rows of $H^{T/S}\in\mathbb R^{(m+1)\times d}$. Let $D_{\mathrm{state}}$, $D_{\mathrm{cum}}$, and $D_{\mathrm{local}}$ map this stack to rows $h_k$, $h_k-h_0$, and $h_k-h_{k-1}$, respectively. With allocation weights $W=\operatorname{diag}(w_1,\ldots,w_m)$ and a supervision basis $R$, the squared alignment loss is
\begin{equation}
\mathcal L_2(D,W,R)=\left\|W^{1/2}\!\left[D H^S-D H^T\right]R\right\|_F^2.
\label{eq:factorized-supervision}
\end{equation}
Targets selects the quantities compared through the temporal operator $D$, Allocation weights their positions through $W$, and Space selects dimension and representation directions through $R$. The training objectives in Section~\ref{sec:alus-instance} use direction and log-norm discrepancies in place of squared error.
\subsection{Equivalent Matching Conditions and Different Error Aggregation}
\label{app:temporal-coupling}\label{app:direct-gradients}
Local and cumulative targets can specify the same exact match while assigning different penalties to deviations from it. The following expressions make this distinction explicit when all valid updates use the same supervision space.
Let $R$ be the common orthonormal supervision basis, $u_k=R^\top\Delta h_k^S$, $v_k=R^\top\Delta h_k^T$, and row $k$ of $E$ be $(u_k-v_k)^\top$. Cumulative targets are $\sum_{j\leq k}u_j$ and $\sum_{j\leq k}v_j$. Under squared Euclidean error,
\begin{equation}
L_{\mathrm{loc}}=\|E\|_F^2,\qquad
L_{\mathrm{cum}}=\|CE\|_F^2=\operatorname{tr}(E^\top GE),\qquad
G_{ij}=m-\max(i,j)+1,
\label{eq:temporal-gram}
\end{equation}
where $C_{ij}=\mathbf1[j\leq i]$ and $G=C^\top C$. Entry $G_{ij}$ counts cumulative targets that contain both errors. The local quadratic form is the identity. Gradients with respect to independent error coordinates are $2E$ and $2GE$. A scalar coefficient rescales but cannot remove off-diagonal coupling, so initial-gradient norm matching does not equate error weights or directions.

\textbf{Direct derivatives in increment coordinates.} Write $U_k=\sum_{j\le k}u_j$ and $V_k=\sum_{j\le k}v_j$. For each target $t$, let $\phi_t=\lambda_{\mathrm{dir},t}d_{\mathrm{dir}}+\lambda_{\mathrm{norm},t}d_{\mathrm{norm}}$ use Equation~\eqref{eq:alignment-discrepancies} with the coefficients for that condition. Holding the teacher fixed and suppressing the common reduction, the two all-valid objectives are
\[
\mathcal J_{\rm loc}=\sum_{k=1}^m\phi_{\rm loc}(u_k,v_k),\qquad
\mathcal J_{\rm cum}=\sum_{k=1}^m\phi_{\rm cum}(U_k,V_k).
\]
Where differentiable, the chain rule gives the following direct derivatives with respect to independent increments. Here $\nabla_1$ differentiates the student argument.
\begin{equation}\label{eq:target-gradients}
\nabla_{u_j}\mathcal J_{\rm loc}=\nabla_1\phi_{\rm loc}(u_j,v_j),
\qquad
\nabla_{u_j}\mathcal J_{\rm cum}=\sum_{k=j}^{m}\nabla_1\phi_{\rm cum}(U_k,V_k).
\end{equation}
The parameter gradient sums $(\partial u_j/\partial\theta)^\top\nabla_{u_j}\mathcal J_t$ over $j$, including dependencies through the recurrence.

\textbf{Direct derivatives in boundary coordinates.} To include State and either allocation, take $x_j=R^\top h^S_j$ as independent coordinates, including the prefix $x_0$. Let $z^S_{t,k},z^T_{t,k}$ be the projected targets from Equation~\eqref{eq:target-quantities} and $g^t_k=w_k\nabla_1\phi_t(z^S_{t,k},z^T_{t,k})$. Set $g^t_0=g^t_{m+1}=0$. For $0\le j\le m$, differentiating the weighted sum of loss terms wherever differentiable gives
\[
\begin{aligned}
\nabla_{x_j}\mathcal J_{\rm state}&=g^{\rm state}_j,\\
\nabla_{x_j}\mathcal J_{\rm cum}&=g^{\rm cum}_j-\mathbf1[j=0]\sum_{k=1}^m g^{\rm cum}_k,\\
\nabla_{x_j}\mathcal J_{\rm loc}&=g^{\rm loc}_j-g^{\rm loc}_{j+1}.
\end{aligned}
\]
Each row follows by collecting the coefficients of $x_j$ in $x_k$, $x_k-x_0$, or $x_k-x_{k-1}$. Multiplying by $R$ gives the direct gradient in the original state coordinates. With $w_m=m$ and other weights zero, Local contributes opposite gradients at $m-1$ and $m$, while State contributes only at $m$.

\textbf{Equivalent exact matching, different penalties.} The cumulative map $C$ is lower triangular with unit diagonal and is invertible. Hence $CE=0$ if and only if $E=0$: with all valid updates and a common projection, exact cumulative and local matching impose the same condition on a pair of trajectories. Exact matching here means equality of the projected student and teacher targets. Away from equality, the objectives can rank errors differently. For two updates and any nonzero vector $a$, local squared error is $2\|a\|^2$ for both $E=(a,-a)^\top$ and $E=(a,a)^\top$. Their cumulative squared errors are $\|a\|^2$ and $5\|a\|^2$, respectively. Cancellation and reinforcement thus change the penalty even though no target information is lost by the invertible cumulative map.

\textbf{How an earlier error affects the next loss.} Consider the direction and log-norm losses in Equation~\eqref{eq:alignment-discrepancies}. Let the projected teacher updates be $v_1=(1,0)$ and $v_2=(0,1)$, and the student updates $u_1=(2,0)$ and $u_2=(0,1)$. The second local update matches exactly, so both loss components vanish at that step. The cumulative changes $(2,1)$ and $(1,1)$ differ in both direction and norm. Holding $u_1$ fixed and changing $u_2$ to $(-1,1)$ reduces the second cumulative loss to zero and increases the second local loss. The first loss term is unchanged.

\textbf{Direction errors at adjacent positions.} We trained one GPT-2 student per target on GSM8K with all valid updates supervised in the answer subspace. The three runs shared initialization, example order, and seed 11. We matched initial alignment-gradient norms on 128 calibration examples. The 51,200 warm-up training examples, calibration set, and 32 fixed diagnostic examples were disjoint.

At each valid position, we normalized the projected student and teacher targets separately at each supervised layer, subtracted the teacher vector from the student vector, and concatenated the differences across the two layers. Table~\ref{tab:adjacent-residuals} reports cosine similarity between these vectors at adjacent positions. Of the 32 diagnostic examples, 27 had at least two valid positions, yielding 42 adjacent pairs (27 at steps 1--2 and 15 at steps 2--3).

\begin{table}[H]
\caption{\textbf{Cosine similarity of adjacent direction errors during warm-up.} Columns give optimizer update counts, with 0 denoting initialization. The first three rows average over 42 pairs. The last two count pairs and examples for which Cumulative has higher cosine similarity than Local. For the example count, we first average over pairs within each example.}
\label{tab:adjacent-residuals}
\centering\normalsize
\begingroup
\setlength{\tabcolsep}{7pt}
\begin{tabular}{lrrrr}
\toprule
\textbf{Target or unit of comparison} & \textbf{0} & \textbf{25} & \textbf{100} & \textbf{200}\\
\midrule
State & $0.4617$ & $0.4535$ & $0.3240$ & $0.3038$\\
Cumulative & $0.6385$ & $0.6369$ & $0.5257$ & $0.5041$\\
Local & $-0.1266$ & $-0.1287$ & $-0.0086$ & $-0.0407$\\
\midrule
Pairs & 42/42 & 42/42 & 42/42 & 41/42\\
Examples & 27/27 & 27/27 & 27/27 & 27/27\\
\bottomrule
\end{tabular}
\endgroup
\end{table}

Of the 128 calibration examples, 100 had adjacent valid positions. At initialization, Cumulative had higher cosine similarity than Local for all 157 pairs in those examples. On the fixed diagnostic set, adjacent direction errors had higher mean similarity under Cumulative than under Local at all four checkpoints, consistent with the error aggregation analysis above.

\subsection{Proposition 1: Invariance of Projected Local Updates}\label{app:projected-invariance}
This proposition identifies the trajectory changes that leave projected local targets unchanged.
For one sample and layer, let row $k$ of $H\in\mathbb R^{(m+1)\times d}$ be $h_k^\top$. Row $k$ of $D\in\mathbb R^{m\times(m+1)}$ has $-1,1$ at columns $k-1,k$ and zeros elsewhere. For $R^\top R=I_q$ and $P=RR^\top$, define $\mathcal T(H)=DHR$. For any $b\in\mathbb R^d$ and $N\in\mathbb R^{(m+1)\times d}$ satisfying $NR=0$,
\begin{equation}
\mathcal T(H+\mathbf1b^\top+N)=\mathcal T(H).
\end{equation}
Conversely, $\mathcal T(H')=\mathcal T(H)$ if and only if $H'-H=\mathbf1b^\top+N$ for some $b,N$ satisfying $NR=0$.

\textbf{Proof.} The forward direction follows from $D\mathbf1=0$ and $NR=0$. For the converse, write $X=H'-H$. Since $DXR=0$, every row of $XR$ equals some $c^\top$. Set $b=Rc$ and $N=X-\mathbf1b^\top$; then $NR=0$. $\square$
Cumulative Targets also cancel trajectory-wide constant offsets. Step-dependent offsets change a local target by $R^\top(b_k-b_{k-1})$.
\subsection{Proposition 2: Error in a Fixed Answer Readout}\label{app:readout-analysis}
The answer basis retains directions of a fixed linear readout. We first bound the accumulated readout error, then state the rank-constrained approximation property of the basis.
Let $A=\widetilde W_{\mathrm{ans}}$, with leading right singular vectors $B$ and descending singular values $\sigma_j$. Take $\sigma_{q+1}=0$ when $q$ covers the rank of $A$.

For one sample and layer, write $P=BB^\top$ and let $\varepsilon_k=\Delta h_k^S-\Delta h_k^T$, $\alpha_k=\|B^\top\varepsilon_k\|_2$, and $\beta_k=\|(I-P)\varepsilon_k\|_2$. Orthogonality of retained and omitted SVD directions after applying $A$ yields
\begin{equation}
\left\|A[(h_m^S-h_0^S)-(h_m^T-h_0^T)]\right\|_2
\leq\sqrt{\sigma_1(A)^2\Bigl(\sum_{k=1}^{m}\alpha_k\Bigr)^2
+\sigma_{q+1}(A)^2\Bigl(\sum_{k=1}^{m}\beta_k\Bigr)^2}.
\label{eq:readout-bound}
\end{equation}

\textbf{Proof.} For $s=\sum_k\varepsilon_k$, SVD orthogonality gives $\|As\|^2=\|APs\|^2+\|A(I-P)s\|^2$. Bound these components by $\sigma_1^2\|B^\top s\|^2$ and $\sigma_{q+1}^2\|(I-P)s\|^2$, apply the triangle inequality to each sum, and use $s=(h_m^S-h_0^S)-(h_m^T-h_0^T)$. $\square$

\textbf{Fixed-readout approximation criterion.} A hidden-state change $\Delta h$ changes the fixed linear score of token $v$ by $W^0[v,:]\Delta h$. Centering the answer-token weight rows removes the common mean of these scores and preserves their pairwise differences. With $P=BB^\top$, the truncated SVD satisfies
\begin{equation}
\min_{Q^2=Q=Q^\top,\,\operatorname{rank}(Q)=q}\|A(I-Q)\|_2
=\|A(I-P)\|_2=\sigma_{q+1}(A).
\label{eq:subspace-minimax}
\end{equation}
This minimizes the worst omitted readout change over unit-length hidden changes for the specified frozen matrix and rank.

\textbf{Worst omitted direction.} Taking $Q=P$ gives $\|A(I-P)\|_2=\sigma_{q+1}$, an attainable upper bound on the minimum in Equation~\eqref{eq:subspace-minimax}. Conversely, for any admissible $Q$, if $q<\operatorname{rank}(A)$, the span of the first $q+1$ right singular vectors has a nonzero intersection with $\ker Q$. For a unit vector $v$ there, $\|A(I-Q)v\|_2=\|Av\|_2\geq\sigma_{q+1}$. Otherwise the lower bound is zero. Thus the minimum is $\sigma_{q+1}$ and is attained by $P$.

Centering preserves pairwise differences in answer-token scores. The error in each difference is at most $\sqrt2$ times the right-hand side of Equation~\eqref{eq:readout-bound}.
\subsection{How the Implemented Losses Bound Projected Error}\label{app:implemented-losses}
To connect the analysis to ALUS training, we bound projected vector error using the direction and log-norm discrepancies, including their numerical stabilization constants.
For one valid pair let $u=B^\top\Delta h^S$, $v=B^\top\Delta h^T$, $a=\|u\|_2$, $b=\|v\|_2$, and $M=\max(a,b)$. The implementation uses cosine floor $\delta=10^{-8}$ and log stabilizer $\epsilon=10^{-6}$. Define
\begin{equation}
\begin{aligned}
d_\delta&=1-\frac{u^\top v}{\max(a,\delta)\max(b,\delta)},\\
\eta&=|\log(a+\epsilon)-\log(b+\epsilon)|,\qquad n=\operatorname{SmoothL1}(\eta,0).
\end{aligned}
\end{equation}
For threshold-1 SmoothL1, $\eta=\psi(n)$ with $\psi(n)=\sqrt{2n}$ if $n\leq1/2$ and $\psi(n)=n+1/2$ otherwise. Including zero vectors,
\begin{equation}
\|u-v\|_2\leq\sqrt{(M+\epsilon)^2\psi(n)^2+2\max(M,\delta)^2d_\delta}.
\label{eq:implemented-loss-bound}
\end{equation}
\textbf{Proof.} Assume without loss of generality $a\geq b$. Then $a-b=(a+\epsilon)(1-\exp(-\eta))\leq(M+\epsilon)\eta$. With $C=\max(a,\delta)\max(b,\delta)$,
\begin{equation}
\|u-v\|_2^2=(a-b)^2+2(Cd_\delta+ab-C)\leq(a-b)^2+2Cd_\delta.
\end{equation}
Use $C\leq\max(M,\delta)^2$. If both norms exceed $\delta$, the direction term reduces to the ordinary cosine discrepancy. $\square$

Substituting this bound for each $\alpha_k$ in Equation~\eqref{eq:readout-bound} connects the direction and log-norm losses in ALUS directly to the error bound for the fixed answer readout.

%% file: tables/table_supp_components.tex
\begin{table}[!htbp]\setlength{\tabcolsep}{4pt}
\centering\normalsize
\caption{\textbf{Targets and teacher--student pairing on GPT-2/GSM8K.} Accuracy is in \%, with all-valid Allocation and the answer subspace. The cyclic shift uses the same coefficients as ALUS.}
\label{tab:component-seeds}
\fitwidth{\begin{tabular}{ccccc}
\toprule
\textbf{Condition} & \textbf{Seed 11} & \textbf{Seed 12} & \textbf{Seed 13} & \textbf{Mean $\pm$ SD}\\
\midrule
\rowcolor{alusblue}
ALUS & 40.94 & 41.24 & 41.32 & $41.17\pm0.20$\\
State & 38.74 & 38.44 & 39.73 & $38.97\pm0.67$\\
Cumulative & 38.67 & 40.18 & 38.67 & $39.17\pm0.88$\\
Cyclic teacher-target shift & 33.81 & 33.13 & 34.42 & $33.79\pm0.64$\\
\bottomrule
\end{tabular}}
\end{table}

%% file: tables/table_23.tex
\begin{table}[!htbp]\setlength{\tabcolsep}{4pt}
\caption{GSM8K correct counts out of 1,319 for the conditions in Table~\ref{tab:delta-interaction} and the full-space control. The last column reports mean accuracy and sample SD across training seeds.}
\label{tab:followup-seeds}
\centering\normalsize
\begin{tabular}{ccccc}
\toprule
\textbf{Space / Allocation} & \textbf{Correct (11)} & \textbf{Correct (12)} & \textbf{Correct (13)} & \textbf{Accuracy (\%)}\\
\midrule
\rowcolor{alusblue}
Answer / all-valid & 540 & 544 & 545 & $41.17\pm0.20$\\
Random / all-valid & 471 & 451 & 474 & $35.28\pm0.95$\\
Answer / last-valid & 434 & 455 & 418 & $33.03\pm1.41$\\
Random / last-valid & 450 & 454 & 442 & $34.02\pm0.46$\\
Full space / all-valid & 430 & 452 & 461 & $33.94\pm1.21$\\
\midrule
State: Answer / all-valid & 511 & 507 & 524 & $38.97\pm0.67$\\
State: Random / all-valid & 463 & 460 & 485 & $35.58\pm1.03$\\
State: Answer / last-valid & 408 & 391 & 384 & $29.90\pm0.94$\\
State: Random / last-valid & 499 & 503 & 499 & $37.93\pm0.18$\\
\bottomrule
\end{tabular}
\end{table}

%% file: tables/table_basis_vocabularies.tex
\begin{table}[!htbp]\setlength{\tabcolsep}{4pt}
\centering\normalsize
\caption{\textbf{Supervision bases under the ALUS objective.} Accuracy is in \% for seeds 11--13. These controls retain local updates, all-valid supervision, direction/log-norm alignment, and valid-pair averaging. All bases have rank 32.}
\label{tab:basis-seeds}
\fitwidth{\begin{tabular}{>{\centering\arraybackslash}p{0.43\linewidth}cccc}
\toprule
\textbf{Condition} & \textbf{Seed 11} & \textbf{Seed 12} & \textbf{Seed 13} & \textbf{Mean $\pm$ SD}\\
\midrule
\rowcolor{alusblue}
ALUS & 40.94 & 41.24 & 41.32 & $41.17\pm0.20$\\
Teacher PCA basis & 34.80 & 34.34 & 34.04 & $34.39\pm0.38$\\
Frequency-matched non-answer basis & 36.54 & 37.76 & 38.29 & $37.53\pm0.89$\\
Full GPT-2 vocab. & 34.87 & 36.85 & 34.42 & $35.38\pm1.29$\\
\bottomrule
\end{tabular}}
\end{table}

%% file: tables/coverage_revision.tex
\begin{table}[H]
\caption{\textbf{GSM8K answer vocabulary coverage.} We report the number of training-answer token types retained, the number of test answers fully covered, and accuracy (\%).}
\label{tab:gsm-vocab-coverage}
\centering\normalsize
\setlength{\tabcolsep}{3pt}
\begin{tabular}{lccc}
\toprule
\textbf{Retention} & \textbf{Retained} & \textbf{Covered} & \textbf{Mean $\pm$ SD}\\
\midrule
$\approx 50\%$ & 801 & 593 & $40.06\pm0.61$\\
$\approx 75\%$ & 1,201 & 915 & $39.95\pm0.47$\\
\rowcolor{alusblue}
100\% & 1,598 & 1,319 & $41.17\pm0.20$\\
\midrule
0\% (non-answer) & 0 & 0 & $37.53\pm0.89$\\
\bottomrule
\end{tabular}
\par\smallskip
\begin{minipage}{0.97\linewidth}\small
The 100\% and 0\% runs average valid pairs within each device microbatch and validate every epoch (16-token cap). The two reduced-vocabulary runs and the full-vocabulary run in Table~\ref{tab:basis-seeds} average over the effective batch and validate every five epochs (128-token cap). All runs share 2,048 validation questions and a 128-token test cap.
\end{minipage}
\end{table}

%% file: tables/table_rank_sensitivity.tex
\begin{table}[!htbp]
\caption{GSM8K accuracy (mean $\pm$ sample SD, three seeds, 40 epochs) and cumulative variance explained in centered answer-token output rows. The main run is shown separately from the rank sweep.}
\label{tab:gsm-rank-sensitivity}
\centering\normalsize
\setlength{\tabcolsep}{4pt}
\begin{tabular}{ccc}
\toprule
\textbf{Rank} & \textbf{Explained variance (\%)} & \textbf{GSM8K accuracy (\%)} \\
\midrule
8   & 28.2 & $34.17\pm0.56$ \\
16  & 38.6 & $39.10\pm0.24$ \\
64  & 64.9 & $39.68\pm0.81$ \\
128 & 76.2 & $37.63\pm0.46$ \\
\midrule
32 (main) & 52.6 & $41.17\pm0.20$ \\
\bottomrule
\end{tabular}
\end{table}

%% file: tables/table_loss_components.tex
\begin{table}[!htbp]\setlength{\tabcolsep}{4pt}
\centering\normalsize
\caption{\textbf{ALUS loss components on GPT-2/GSM8K.} We report mean accuracy (\%) and sample SD across three seeds. Single-component conditions use initial-gradient calibration; Targets, Allocation, and Space are unchanged.}
\label{tab:loss-seeds}
\fitwidth{\begin{tabular}{cc}
\toprule
\textbf{Condition} & \textbf{Mean $\pm$ SD}\\
\midrule
\rowcolor{alusblue}
ALUS & $41.17\pm0.20$\\
Direction only & $39.83\pm1.16$\\
Log-norm only & $33.26\pm1.35$\\
\bottomrule
\end{tabular}}
\end{table}

%% file: tables/table_alignment_weight_scale.tex
\begin{table}[!htbp]
\caption{\textbf{ALUS alignment weights and GSM8K accuracy (\%).} We set the direction and log-norm weights to $s(4.0,0.8)$ and keep both CE weights at 1. Shading marks the default setting.}
\label{tab:alignment-weight-scale}
\centering\normalsize
\setlength{\tabcolsep}{6pt}
\begin{tabular}{cc}
\toprule
$\bm{s}$ & \textbf{Mean $\pm$ SD}\\
\midrule
$0.5$ & $37.40\pm0.46$\\
\rowcolor{alusblue}
$1$ & $41.17\pm0.20$\\
$2$ & $39.40\pm0.55$\\
\bottomrule
\end{tabular}
\end{table}

%% file: tables/table_pythia_complete.tex
\begin{table}[!htbp]\setlength{\tabcolsep}{4pt}
\centering\normalsize
\caption{\textbf{Pythia-1B on GSM8K.} Accuracy (\%) across seeds 11--13 with sample SD. The last two rows report paired allocation differences (pp) under Local. All conditions retain answer and reference-text CE.}
\label{tab:pythia-complete}\label{tab:pythia-targets}\label{tab:pythia-seeds}\label{tab:pythia-efficacy-seeds}
\fitwidth{\begin{tabular}{>{\centering\arraybackslash}p{0.43\linewidth}cccc}
\toprule
\textbf{Condition} & \textbf{Seed 11} & \textbf{Seed 12} & \textbf{Seed 13} & \textbf{Mean $\pm$ SD}\\
\midrule
\rowcolor{alusblue}
Local / all-valid / answer (ALUS) & 26.54 & 26.38 & 26.69 & $26.54\pm0.15$\\
State / all-valid / answer & 24.11 & 24.18 & 24.64 & $24.31\pm0.29$\\
Cumulative / all-valid / answer & 23.28 & 26.23 & 24.18 & $24.56\pm1.51$\\
\midrule
Local / all-valid / random & 24.26 & 23.88 & 24.72 & $24.29\pm0.42$\\
Local / last-valid / answer & 24.56 & 25.17 & 25.47 & $25.07\pm0.46$\\
Local / last-valid / random & 25.09 & 23.96 & 24.79 & $24.61\pm0.59$\\
\midrule
No alignment & 22.67 & 23.35 & 22.82 & $22.95\pm0.36$\\
\midrule
All-valid minus last-valid, answer (pp) & 1.97 & 1.21 & 1.21 & $1.47\pm0.44$\\
All-valid minus last-valid, random (pp) & -0.83 & -0.08 & -0.08 & $-0.33\pm0.44$\\
\bottomrule
\end{tabular}}
\end{table}

%% file: tables/table_opt_gsm_seeds.tex
\begin{table}[!htbp]
\caption{OPT-1.3B/GSM8K accuracy (\%) and paired gains (pp) for seeds 11--13. The final column gives the mean and sample SD.}
\label{tab:opt-gsm-seeds}
\centering\normalsize
\setlength{\tabcolsep}{4pt}
\begin{tabular}{ccccc}
\toprule
 \textbf{Condition} & \textbf{Seed 11} & \textbf{Seed 12} & \textbf{Seed 13} & \textbf{Mean $\pm$ SD} \\
\midrule
 ALUS & 32.45 & 32.83 & 32.30 & $32.52\pm0.27$ \\
 No alignment & 30.25 & 31.84 & 31.77 & $31.29\pm0.90$ \\
\midrule
 ALUS minus no alignment (pp) & +2.20 & +0.99 & +0.53 & $+1.24\pm0.86$ \\
\bottomrule
\end{tabular}
\end{table}

%% file: tables/table_prosqa_factorial.tex
\begin{table}[!htbp]\setlength{\tabcolsep}{4pt}
\centering\normalsize
\caption{Accuracy (\%) for seven supervision conditions and the no-alignment control on the same 500 official ProsQA test questions. All conditions share the GPT-2 student architecture and frozen CoT teacher. We report the mean and sample SD across seeds 11--13.}
\label{tab:prosqa-factorial}
\begin{tabular}{lc}
\toprule
\textbf{Condition} & \textbf{Mean $\pm$ SD} \\
\midrule
\rowcolor{alusblue}
Local / all-valid / answer & $89.53\pm1.33$ \\
Local / last-valid / answer & $86.60\pm1.71$ \\
Local / all-valid / random & $88.40\pm1.59$ \\
Local / last-valid / random & $87.87\pm2.12$ \\
\midrule
State / all-valid / answer & $88.47\pm2.00$ \\
Cumulative / all-valid / answer & $87.53\pm1.03$ \\
Local / all-valid / full space & $87.73\pm1.72$ \\
\midrule
No alignment & $81.47\pm4.63$ \\
\bottomrule
\end{tabular}
\end{table}

%% file: tables/prosqa_vocabulary_revision.tex
\begin{table}[!htbp]
\caption{ProsQA accuracy (\%) for two rank-32 bases. The last column reports the mean and sample SD across three seeds.}
\label{tab:prosqa-vocab-source}
\centering\normalsize
\setlength{\tabcolsep}{4pt}
\begin{tabular}{cc}
\toprule
\textbf{Basis} & \textbf{Mean $\pm$ SD} \\
\midrule
Answer tokens & $89.53\pm1.33$ \\
Full vocabulary & $88.33\pm0.76$ \\
\bottomrule
\end{tabular}
\par\smallskip
\begin{minipage}{0.97\linewidth}\small
The answer-basis runs average valid pairs within each device microbatch and validate every epoch. The full-vocabulary runs average over the effective batch and validate every five epochs.
\end{minipage}
\end{table}

%% file: tables/table_10.tex
\begin{table}[!htbp]\setlength{\tabcolsep}{4pt}
\caption{Numeric distribution-shift tasks, evaluated without additional training. Accuracy (\%) and differences (pp) are reported over three seeds.}
\label{tab:a6-ood}
\centering
\normalsize
\begin{tabular}{cccc}
\toprule
\textbf{Dataset} & \textbf{ALUS} & \textbf{No alignment} & \textbf{Difference} \\
\midrule
SVAMP(1,000) & 39.80\sd{0.95} & 31.93\sd{0.74} & $+7.87$ \\
ASDiv(2,098) & 53.53\sd{0.38} & 46.65\sd{0.51} & $+6.88$ \\
MultiArith(174) & 84.48\sd{2.63} & 62.45\sd{1.76} & $+22.03$ \\
\bottomrule
\end{tabular}

\end{table}

%% file: tables/training_cost_revision.tex
\begin{table}[!htbp]
\caption{Mean time per optimizer update and peak allocated memory on one RTX 5090. Times average eight updates after two warm-up updates at effective batch size 256. Memory is reported in GiB.}
\label{tab:training-update-cost}
\centering\normalsize
\setlength{\tabcolsep}{4pt}
\begin{tabular}{ccc}
\toprule
\textbf{Condition} & \textbf{Seconds/update} & \textbf{Peak allocated} \\
\midrule
No alignment & 2.314 & 11.61 \\
ALUS & 2.636 & 12.16 \\
\bottomrule
\end{tabular}
\end{table}

%% file: diagnostics_revision.tex
\section{Intermediate Computation and Statistical Analysis}\label{app:new-analyses}

\subsection{Intermediate Arithmetic Results}\label{app:intermediate}

\textbf{Reading out the first result.} We fix the target to Local and vary Allocation and Space to test how they affect the readout of intermediate results. A student trained without alignment serves as a reference. We fit separate linear ridge classifiers at the prefix ($h_0$) and after each update ($h_1,h_2,h_3$), using frozen final-layer states. The student sees only the question. Labels are first-operation results from 10 to 30. Variants of each first expression share a split. The four conditions in Table~\ref{tab:probe-position} use the same 1,890 training, 630 validation and 630 test questions, probe capacity and selection rule. With shuffled training labels, mean accuracy across updates ranges from 4.34\% to 5.49\% across conditions (uniform guessing 4.76\%).

\begin{table}[H]
\caption{\textbf{Allocation and Space on two-operation arithmetic.} Accuracies are percentages. Results average seeds 11--13. Mean 1--3 reports the mean and sample SD across seeds after averaging readout accuracy over the three updates. All 3 requires correct readout of the first result at $h_1,h_2,h_3$ on the same question. Final scores the student's answer (16-token cap). Shading marks ALUS.}
\label{tab:probe-position}
\centering\normalsize
\setlength{\tabcolsep}{3pt}
\begin{tabular}{@{}lllrrrrcrr@{}}
\toprule
\textbf{Target} & \textbf{Allocation} & \textbf{Space} & $\bm{h_0}$ & $\bm{h_1}$ & $\bm{h_2}$ & $\bm{h_3}$ & \textbf{Mean 1--3} & \textbf{All 3} & \textbf{Final} \\
\midrule
\rowcolor{alusblue}
Local & All & Answer & 13.28 & 91.64 & 91.75 & 91.38 & $91.59\pm1.65$ & 90.37 & 91.32 \\
Local & Last & Answer & 44.66 & 38.62 & 27.20 & 27.25 & $31.02\pm1.71$ & 14.44 & 71.90 \\
Local & All & Random & 8.25 & 65.13 & 53.97 & 45.56 & $54.89\pm2.73$ & 36.56 & 64.60 \\
\midrule
\multicolumn{3}{@{}l}{No alignment} & 20.58 & 22.22 & 23.70 & 23.86 & $23.26\pm4.43$ & 15.13 & 59.37 \\
\bottomrule
\end{tabular}
\end{table}

\textbf{Allocation and Space.} With Local targets and all valid positions supervised in the answer subspace, the probes recover the first result at all three updates on 90.37\% of test questions (Table~\ref{tab:probe-position}). This fraction is 14.44\% when we supervise only the last valid position and 36.56\% when we supervise all valid positions in a random subspace of the same rank.

\textbf{Subspace component transfer.} In a separate diagnostic we replace part of the input to update 2, $e_2=h^S_{1,L}$. Given recipient $r$, donor $d$ and orthonormal basis $U$, we use $e_2^r+UU^\top(e_2^d-e_2^r)$, recompute updates 2 and 3, and decode greedily (128-token cap). For donor $(5+6)\times3$ and recipient $(3+4)\times2$, the hybrid answer is $11\times2=22$. We use the first 128 of 256 pairs (seed 20260915) without filtering by performance. The original answers and the hybrid answer are distinct in every pair.

The three random bases (Gaussian draws followed by QR, seed 20260916) are fixed across models and distinct from the random training basis. All replacement subspaces in Table~\ref{tab:arithmetic-subspace-transfer} have rank 32. We retain the original magnitude of the projected difference between donor and recipient.

\input{tables/table_arithmetic_subspace_transfer.tex}

\par
\subsection{Paired Accuracy Comparisons}\label{app:paired-statistics}

We pair GPT-2 students by training seed to compute accuracy differences (Table~\ref{tab:seed-differences}).

\begin{table}[H]
\caption{Accuracy differences in percentage points (ALUS minus control). We report the mean and sample SD of paired differences across seeds 11--13.}
\label{tab:seed-differences}
\centering\normalsize
\setlength{\tabcolsep}{4pt}
\begin{tabular}{llc}
\toprule
\textbf{Task} & \textbf{Control} & \textbf{Mean $\pm$ SD} \\
\midrule
GSM8K & Cumulative & $+2.00\pm0.83$ \\
ProsQA & Cumulative & $+2.00\pm2.25$ \\
\midrule
GSM8K & No alignment & $+8.31\pm1.54$ \\
GSM8K & SIM-CoT adaptation & $+4.88\pm0.74$ \\
ProsQA & All-valid / random & $+1.13\pm2.83$ \\
ProsQA & No alignment & $+8.07\pm3.30$ \\
\bottomrule
\end{tabular}
\end{table}

\textbf{Random training bases.} To examine sensitivity to the choice of random basis, we compare the answer basis with four independently sampled random bases on GPT-2/GSM8K. All runs use Local targets, all-valid supervision, rank 32, both CE terms, and 40 epochs. We align directions only, averaging losses first within each example and then over examples with valid spans. We calibrate the coefficient for each basis to match the initial alignment-gradient norm. Within each seed, all four comparisons use the same answer-basis run. The answer basis yields higher accuracy than all four random bases in each of the three seeds, with a mean paired gain of 4.95 pp (Table~\ref{tab:multi-basis}).
\input{tables/table_random_training_bases.tex}

%% file: tables/table_arithmetic_subspace_transfer.tex
\begin{table}[H]
\caption{\textbf{Hybrid-answer accuracy after subspace transfer at $e_2=h^S_{1,L}$.} Results average over 128 fixed pairs and three training seeds.}
\label{tab:arithmetic-subspace-transfer}
\centering\normalsize
\setlength{\tabcolsep}{4pt}
\begin{tabular}{ccc}
\toprule
\textbf{Training basis} & \textbf{Replacement subspace} & \textbf{Hybrid accuracy (\%)} \\
\midrule
Answer (ALUS) & Answer & 17.97 \\
Answer (ALUS) & Random (three bases) & 0 in each \\
Random & Answer & 0.78 \\
\bottomrule
\end{tabular}
\end{table}

%% file: tables/table_random_training_bases.tex
\begin{table}[H]
\centering\normalsize
\caption{\textbf{Direction-only comparison across random training bases.} We report mean accuracy (\%) and paired answer-minus-random gaps (pp). The answer reference scores 39.50\%, 39.65\%, and 40.86\% (mean 40.01\%). Draw 1 uses the random basis of Table~\ref{tab:delta-interaction}.}
\label{tab:multi-basis}
\setlength{\tabcolsep}{6pt}
\begin{tabular}{lrrrr}
\toprule
\textbf{Random basis} & \textbf{Mean accuracy} & \textbf{Gap, seed 11} & \textbf{Gap, seed 12} & \textbf{Gap, seed 13}\\
\midrule
Draw 1 & 35.28 & $+4.62$ & $+3.64$ & $+5.91$\\
Draw 2 & 33.79 & $+5.23$ & $+6.14$ & $+7.28$\\
Draw 3 & 35.25 & $+4.09$ & $+4.70$ & $+5.46$\\
Draw 4 & 35.91 & $+2.96$ & $+2.20$ & $+7.13$\\
\bottomrule
\end{tabular}
\end{table}